\documentclass[10pt,twocolumn,letterpaper]{article}

\usepackage[pagenumbers]{cvpr}

\usepackage{multirow}
\usepackage{tabularx}
\usepackage{colortbl}
\usepackage{caption}

\definecolor{cvprblue}{rgb}{0.21,0.49,0.74}
\usepackage[pagebackref,breaklinks,colorlinks,allcolors=cvprblue,hypertexnames=false]{hyperref}

\def\confName{CVPR}
\def\confYear{2027}

\title{ConFD: Concept-Driven Deepfake Detection}

\author{
    Yueying Gao$^{1,2}$ \quad
    Dongliang Chang$^{1,2}$ \quad
    Bosen Xie$^{1,2}$ \quad
    Haotian Qin$^{1,2}$ \\[2pt]
    Kongming Liang$^{1,2}$ \quad
    Jian Zhao$^{3}$ \quad
    Zhanyu Ma$^{1,2}$ \\[5pt]
    $^{1}$Beijing University of Posts and Telecommunications \\
    $^{2}$Beijing Key Laboratory of Multimodal Data Intelligent Perception and Governance \\
    $^{3}$Institute of Artificial Intelligence (TeleAI), China Telecom
}

\begin{document}
\maketitle

\begin{abstract}
Deepfake detection is commonly formulated as a binary classification problem, where models produce real or fake predictions without exposing the underlying reasoning process. While effective, this formulation fundamentally limits interpretability and trust in high-stakes scenarios.
Concept Bottleneck Models (CBMs) provide a natural formulation for model interpretability by introducing the concept layer.
However, CBMs fundamentally breaks down in deepfake detection: the concept bottleneck collapses into a trivial proxy of the prediction under binary supervision, progressively suppressing instance-level forensic evidence and overlooking concept dependencies. We term this failure mode \textbf{Concept Collapse}.
To address this issue, we propose \textbf{ConFD}, a concept-driven deepfake detection framework that enables structured reasoning with instance-level forensic evidence.
We construct \textbf{FF-Concept}, a large-scale forensic concept library with 5,271 concepts organized into 507 evidence groups, and design a task-oriented pipeline with polarity-aware concept activation and concept relation modeling.
Experiments demonstrate the proposed ConFD achieves state-of-the-art detection performance while providing trustworthy and intervenable explanations.
\end{abstract}

\section{Introduction}
Deepfake detection is typically formulated as a binary classification problem, where a model predicts whether an image is real or fake \cite{qian2020f3net,shiohara2022sbi,gao2023sat,qin2025infofd,qin2026increfa}. While this formulation has led to impressive accuracy, it fundamentally limits how decisions can be understood and trusted. In real-world forensic analysis, conclusions are not drawn from labels alone, but from concrete visual evidence. Existing detectors, however, collapse such evidence into a single prediction, offering no visibility into the reasoning process. As a result, their outputs are difficult to interpret or correct, restricting their use in high-stakes scenarios such as multimedia forensics \cite{verdoliva2020mediaforensics} and misinformation analysis \cite{shu2017mis}.

\begin{figure}[!t]
    \centering
    \includegraphics[width=0.45\textwidth]{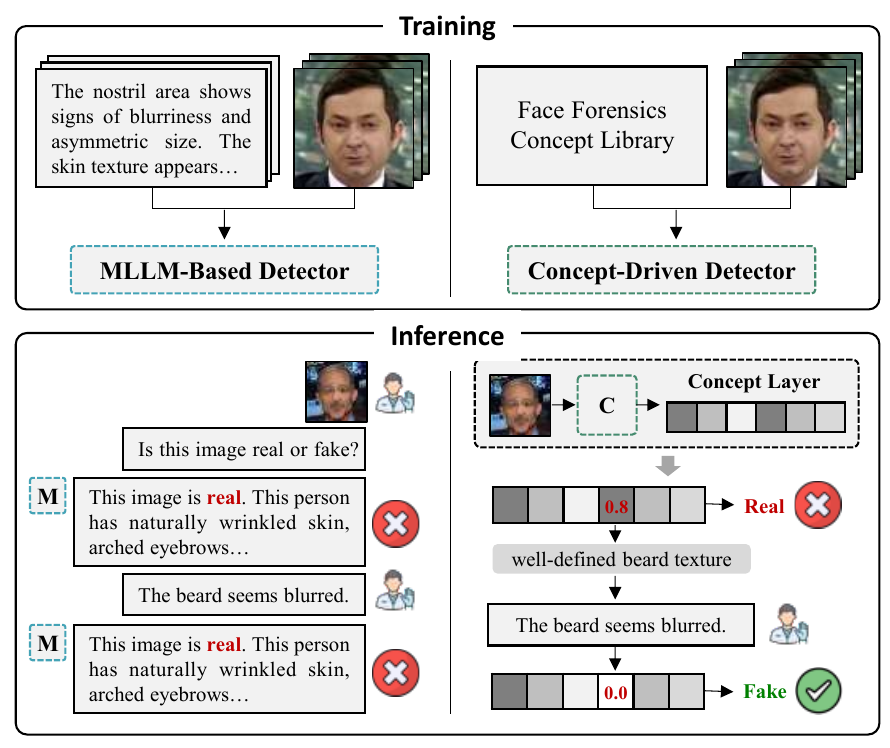}
    \caption{Comparison of interpretability between MLLM-based deepfake detectors and concept-driven deepfake detectors.}
    \label{fig:concept_driven}
\vspace{-0.4cm}
\end{figure}

To address this limitation, recent studies have explored MLLM-based explainable deepfake detection, where models jointly predict authenticity and generate natural-language rationales \cite{guo2025m2f2,zhang2024ddvqa,sun2025vlfdd,yu2025lvlm,gao2026fakereasoning,wen2025fakevlm}.
However, as illustrated in Figure~\ref{fig:concept_driven}, their free-form explanations often exhibit repetitive, template-like patterns and lack grounding in instance-specific visual evidence.
More importantly, these explanations are not explicitly integrated into the decision-making process, making it difficult to inspect or correct through human intervention.
Consequently, these MLLM-based detectors primarily describe \emph{what} the model predicts, rather than exposing \emph{why} the prediction is made.

This limitation suggests that interpretability in deepfake detection should be formulated not as a post-hoc description problem, but as an explicit reasoning process, where forensic evidence directly contributes to predictions and can be inspected and corrected.
As illustrated in Figure~\ref{fig:concept_driven}, Concept Bottleneck Models (CBMs) \cite{koh2020cbm} provide a natural framework for this paradigm by introducing an interpretable concept layer along the \textit{image $\rightarrow$ concept $\rightarrow$ class} reasoning chain.
Building on pretrained vision-language models, VLM-based CBMs (VLM-CBMs) \cite{oikarinen2023lfcbm,yang2023labo,srivastava2024vlg} further enable concept activation through image-text alignment without requiring manual concept annotations.
Recent studies have further extended VLM-CBMs to deepfake detection.
DF-CBM \cite{tsoumplekas2026dfcbm} employs region-aware concept attention for explanations and interventions, while ForensicConcept \cite{zhou2026forensicconcept} learns transferable representations through a concept codebook.
However, DF-CBM relies on only six predefined forensic concepts, while the codebook of ForensicConcept lacks interpretable forensic semantics.
These limitations highlight the need for a comprehensive forensic concept library with fine-grained coverage and explicit semantics.

Beyond limitations in concept library, our analysis reveals a fundamental failure mode when standard VLM-CBMs are applied to deepfake detection.
Standard VLM-CBMs are primarily designed to expose class-level semantics, whereas deepfake detection requires instance-specific forensic evidence. This mismatch can reduce the concept bottleneck to a proxy for predicted labels, where a few class-correlated concepts serve as shortcuts and repeatedly dominate predictions across different images. We term this failure mode \textbf{Concept Collapse} and characterize it through concept diversity and validity in Section~\ref{sec:task_formulation}. Our empirical analysis reveals consistent patterns across different VLM backbones and test datasets.
Based on the analysis, we further identify two key limitations in adapting VLM-CBMs to deepfake detection.
First, weak and ambiguous concept perception: fine-grained forensic cues are often subtle and polarity-dependent, making them difficult to capture through the global image-text alignment of pretrained VLMs \cite{singh2024learn,alhamoud2025vision,yuksekgonul2022and}.
Second, inadequate modeling of concept relations: forensic cues exhibit co-occurrence and mutual-exclusion patterns, yet standard CBMs typically treat concepts as independent variables, failing to integrate related evidence or resolve conflicting cues.

To address these limitations, we propose \textbf{ConFD}, a concept-driven deepfake detection framework that enables structured reasoning with instance-level
forensic evidence.
First, we construct \textbf{FF-Concept}, a forensic concept library with 5,271 professional, fine-grained, and polarity-aware concepts organized into 507 evidence groups, providing the vocabulary to express diverse forensic evidence.
Building on this concept library, ConFD introduces two complementary modules.
(1) \textbf{Polarity-aware Concept Activation} (PCA) learns fine-grained concept activations through supervision derived from forensic explanations. It aggregates localized visual evidence using forgery queries and employs contrastive alignment with opposite-polarity hard negatives, improving instance-specific concept activation and mitigating concept collapse.
(2) \textbf{Concept Relation Modeling} (CRM) incorporates predefined concept relationships into the decision process. It aggregates semantically related concepts into group-level evidence and discourages the simultaneous activation of mutually exclusive groups, establishing a structured \textit{concept $\rightarrow$ group $\rightarrow$ class} reasoning chain.
Furthermore, the explicit reasoning chain enables human experts to inspect and intervene on forensic evidence, making the decision-making process interpretable and correctable.

\section{Related Work}

\subsection{Explainable Deepfake Detection.}

Recent explainable deepfake detectors primarily employ MLLMs to complement authenticity predictions with textual explanations.
DD-VQA \cite{zhang2024ddvqa} formulates detection as visual question answering, while VLFFD \cite{sun2025vlfdd} aligns visual features with natural-language descriptions.
Subsequent methods, including M2F2-Det \cite{guo2025m2f2}, LVLM-DFD \cite{yu2025lvlm}, identity-aware approaches \cite{xu2026identity}, and FakeVLM \cite{wen2025fakevlm}, integrate detection and explanation through cross-modal alignment and supervised fine-tuning.
FakeReasoning \cite{gao2026fakereasoning} further introduces structured reasoning supervision to align visual evidence with reasoning traces, while Veritas \cite{tan2025veritas} explores pattern-aware reasoning with adaptive planning and self-reflection.
Despite these advances, generated explanations may still rely on generic forgery cues rather than discriminative evidence from individual images.
Moreover, even when reasoning is explicitly supervised, its textual outputs do not necessarily constitute interpretable intermediate variables that determine the prediction.

\subsection{Concept Bottleneck Models.}

\begin{figure*}
    \centering
    \includegraphics[width=\textwidth]{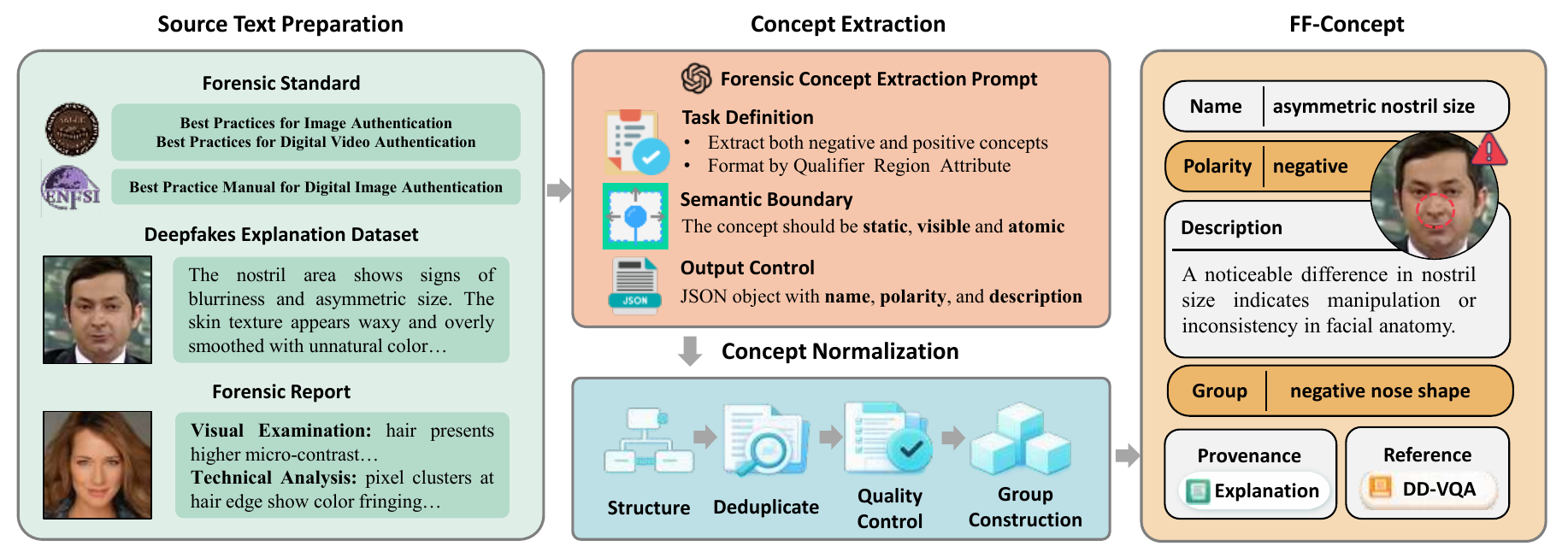}
    \caption{The construction pipeline of the proposed FF-Concept. The sample on the right shows the final structure of each concept. }
    \label{fig:ff_concept}
\vspace{-0.4cm}
\end{figure*}

Concept bottleneck models factor predictions through an interpretable \textit{image $\rightarrow$ concept $\rightarrow$ class} pipeline \cite{koh2020cbm}.
Recent vision-language CBMs leverage pretrained vision-language representations to construct concept bottlenecks without costly manual annotations.
Representative methods include Label-Free CBM \cite{oikarinen2023lfcbm}, LaBo \cite{yang2023labo}, VLG-CBM \cite{srivastava2024vlg}, and V2C-CBM \cite{he2025v2c}, which explore language-guided concept construction and visual grounding.
Beyond independent concepts, existing studies investigate concept dependencies \cite{raman2024understanding} through probabilistic modeling \cite{vandenhirtz2024stochastic}, hierarchical structures \cite{panousis2024cfcbm}, and relational or causal frameworks \cite{barbiero2024relational,dominici2024causal,de2025causally}.
Recent studies have extended concept-based representations to visual forgery detection.
DF-CBM \cite{tsoumplekas2026dfcbm} employs region-aware concept attention for localized explanations and interventions, while ForensicConcept \cite{zhou2026forensicconcept} learns transferable representations through a concept codebook.

Despite these advances, existing approaches face several limitations in deepfake detection.
Regarding concept representation, DF-CBM uses only six predefined concepts, while the learned codebook of ForensicConcept lacks interpretable forensic semantics.
More fundamentally, standard VLM-CBMs tend to rely on a small set of class-correlated concepts across different images, reflecting limitations in both concept activation and concept decision. Global image-text alignment often struggles to capture subtle, localized forensic cues and distinguish opposite-polarity concepts \cite{singh2024learn,alhamoud2025vision,yuksekgonul2022and}, while existing concept relation modeling does not explicitly account for the semantic grouping and mutual exclusivity of forensic evidence.

\section{FF-Concept}

Existing VLM-CBMs \cite{oikarinen2023lfcbm,yang2023labo,srivastava2024vlg} typically construct concept spaces from general visual semantics, lacking domain-specific forensic knowledge.
Recent efforts, such as DF-CBM \cite{tsoumplekas2026dfcbm} and ForensicConcept \cite{zhou2026forensicconcept}, introduce forensic concepts but remain limited in semantic coverage or human interpretability.
To this end, we construct FF-Concept, a large-scale forensic concept library that integrates knowledge from multiple forensic sources and organizes fine-grained, polarity-aware concepts, as illustrated in Figure~\ref{fig:ff_concept}.
FF-Concept provides the semantic foundation for evidence-grounded activation and structured forensic reasoning.

\subsection{Source Text Preparation}

To ensure semantic diversity, we collect source text from three complementary sources. (1) \textbf{Forensic Standards.} We collect 7 representative standards from different regions and organizations, covering image and video authentication and providing domain-specific forensic knowledge. (2) \textbf{Deepfake Explanation Datasets.} We collect multiple deepfake explanation datasets, including VLFFD~\cite{sun2025vlfdd}, FakeClue~\cite{wen2025fakevlm}, DD-VQA~\cite{zhang2024ddvqa}, and ExDDV~\cite{hondru2026exddv}. These datasets provide fine-grained annotations describing forgery cues. (3) \textbf{GPT-Generated Forensic Reports.} To expand coverage of diverse forgery patterns, we sample 40 images from each of five forgery categories in ScaleDF~\cite{wang2025scaledf}, including face swapping, reenactment, synthesis, attribute editing, and talking face generation. GPT-5 is then used to generate forensic reports for these images.

\subsection{Concept Extraction}

To extract concepts from source texts, we design a \textit{Forensics Concept Extraction Prompt} to guide GPT-5 along three aspects:
(1) \textbf{Task Definition.} Extract forensic evidence into structured concepts with two polarities: negative for anomalies and positive for normal patterns. Concept names follow a standardized \textit{qualifier\_region\_attribute} format.
(2) \textbf{Semantic Constraints.} Concepts must be static, visually observable, and attribute-specific to ensure interpretability.
(3) \textbf{Output Format.} Each concept contains three fields: \textit{name}, \textit{polarity}, and \textit{description}.

\subsection{Concept Normalization}
\label{sec:Concept Normalization}

To normalize the original concepts, we perform the following steps:
(1) \textbf{Deduplication. }
We embed concept name–description pairs and merge those with cosine similarity above 0.85, followed by name-based deduplication at a threshold of 0.90. This process eliminates 32.18\% of redundant concepts.
(2) \textbf{Quality Control.}
We use GPT-5 to identify and remove low-quality concepts involving dynamic, non-visible, or explicitly negated descriptions, eliminating 19.34\% of the concepts.
(3) \textbf{Group Construction.}
To enhance structural organization and facilitate concept relation modeling, we organize concepts into evidence groups based on three dimensions: region, attribute, and polarity. Each concept may involve one or two regions to capture cross-region forensic patterns. We define regular-expression dictionaries comprising 12 region categories (Eye, Eyebrow, Nose, Mouth, Hair, Skin, FaceRegion, Edge, Body, Apparel, Background, and Global) and 10 attribute categories (Texture, Illumination, Artifact, Shape, Color, Clarity, Blending, Position, Scale, and Context). Finally, we assign concepts to evidence groups based on the matched regions, attributes, and polarities.

\begin{figure}
    \centering
    \captionsetup{skip=1pt}
    \includegraphics[width=0.45\textwidth]{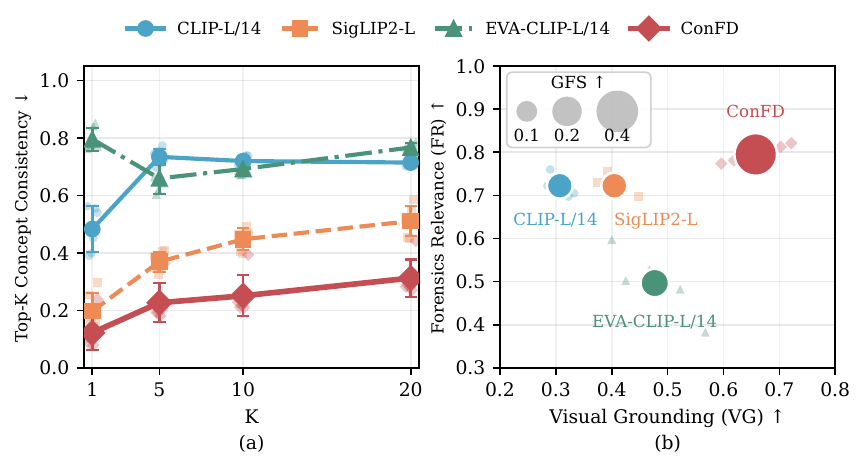}
    \caption{(a) Top-$K$ Concept Consistency.
    (b) Validity of the Top-10 contributing concepts, where bubble area is proportional to Grounded Forensic Support scores.}
    \label{fig:concept-collapse}
    \vspace{-0.4cm}
\end{figure}

\subsection{Dataset Statistics}

FF-Concept contains 5,271 concepts, including 1,354 positive and 3,917 negative concepts. In terms of provenance, 234 concepts are derived from forensic standards, 2,147 from generated forensic reports, and 2,919 from deepfake explanation datasets. These concepts are organized into 507 groups, comprising 197 positive and 310 negative groups.

\section{Approach}

\begin{figure*}[t]
    \centering
    \includegraphics[width=\textwidth]{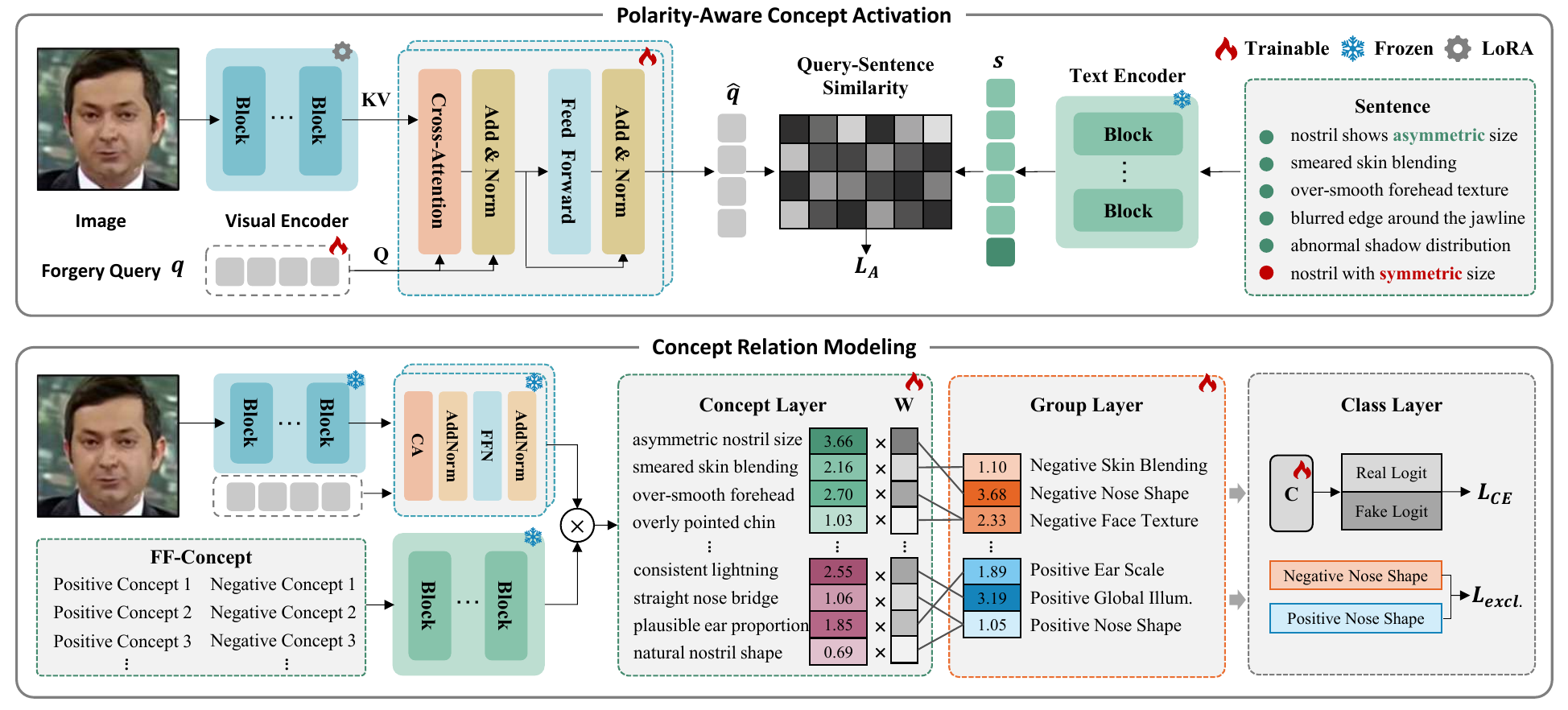}
    \caption{The proposed ConFD incorporates Polarity-aware Concept Activation (PCA) to ground concept activations in fine-grained, polarity-aware visual evidence, and Concept Relation Modeling (CRM) to perform structured \textit{concept $\rightarrow$ group $\rightarrow$ class} reasoning.}
    \label{fig:confd}
\vspace{-0.4cm}
\end{figure*}

\subsection{Concept Collapse Analysis}
\label{sec:task_formulation}

We first formulate deepfake detection with a standard VLM-CBM.
Given an image $I_i $ with label
$y_i \in \mathcal{Y}=\{0,1\}$, where $0$ and $1$ denote real and fake,
The pretrained visual encoder $f_v$ extracts the image feature
$\mathbf{v}_i=f_v(I_i)$, and its text encoder $f_t$ encodes $N_c$ concepts in FF-Concept
$\mathcal{C}$ as
$\mathbf{t}_j=f_t(C_j)$.
The \textbf{concept activation} is calculated as:
{\begin{equation}
\label{eq:activation}
a_{i,j}
=
\operatorname{cos}(\mathbf{v}_i,\mathbf{t}_j)
=
\frac{\mathbf{v}_i^{\top}\mathbf{t}_j}
{\|\mathbf{v}_i\|_2\|\mathbf{t}_j\|_2},
\end{equation}
}
\noindent which is then mapped to the prediction $\hat{y}_i=f(\mathbf{a}_i)$ by a linear classifier.
The \textbf{concept contribution} is defined as
$\mathbf{c}_i=\mathbf{a}_i\odot\mathbf{w}_{\hat{y}_i}$.
In this section, we quantify concept collapse from two perspectives: diversity and validity.
First, we define \textbf{Top-$K$ Concept Consistency}, which quantifies the overlap among the top-contributing concepts across images. Let $\operatorname{TopK}(\mathbf{c}_i)$ denote the indices of Top-$K$ contributing concepts of image $I_i$, the metric is defined as:
{\begin{equation}
\mathrm{CC}@K
=
\frac{2}{N(N-1)}
\sum_{i<j}
\frac{
\left|
\operatorname{TopK}(\mathbf{c}_i)
\cap
\operatorname{TopK}(\mathbf{c}_j)
\right|
}{K},
\end{equation}
}where $N$ is the number of images within a predicted class.
We compute $\mathrm{CC}@K$ separately for the predicted classes and report macro average.
To assess validity, we employ GPT-5.6 Sol as an evaluator to assess the Top-10 contributing concepts as individual forensic claims using three metrics: Visual Grounding measures whether a claim is visually supported by the image; Forensic Relevance assesses its relevance to authenticity assessment; and Grounded Forensic Support evaluates whether it is visually grounded, forensically relevant, and consistent with the predicted label.
The detailed protocol is provided in Section~\ref{sec:exp-explanation}.

We build VLM-CBMs with CLIP-L/14 \cite{radford2021clip}, SigLIP2-L \cite{tschannen2025siglip}, and EVA-CLIP-L/14 \cite{sun2023eva}, train them on FaceForensics++ ~\cite{rossler2019ff++}, and evaluate them on six test sets in DeepfakeBench \cite{yan2023deepfakebench}.
Results in Figure~\ref{fig:concept-collapse} reveal clear symptoms of concept collapse in standard VLM-CBMs.
In terms of diversity, all three baselines exhibit substantially high $\mathrm{CC}@K$, indicating repeated reliance on similar concepts across images.
In terms of validity, CLIP and SigLIP achieve relatively high FR but low VG, suggesting that forensic concepts are not necessarily grounded in images, while EVA-CLIP exhibits weaker forensic relevance.

These observations motivate addressing two key limitations.
First, weak and ambiguous concept perception: global vision-language alignment often fails to capture subtle, localized forensic artifacts and distinguish concepts with opposite forensic polarities \cite{singh2024learn,alhamoud2025vision}.
Second, inadequate concept-relation modeling: conventional CBMs make decisions from flat concept activations without explicitly accounting for semantic grouping and mutual exclusivity among forensic evidence.
To address these limitations, ConFD introduces Polarity-aware Concept Activation (PCA) to enhance fine-grained evidence perception and polarity discrimination, and Concept Relation Modeling (CRM) to aggregate related concepts and suppress conflicting evidence, enabling structured and intervenable \textit{concept $\rightarrow$ group $\rightarrow$ class} reasoning, as illustrated in Figure~\ref{fig:confd}.

\subsection{Polarity-Aware Concept Activation}

Pretrained VLMs rely primarily on global image-text alignment, often overlooking localized forensic cues and confusing semantically similar concepts with opposite forensic polarities (e.g., consistent vs. inconsistent facial lighting) \cite{singh2024learn,alhamoud2025vision}. To address these limitations, we propose Polarity-aware Concept Activation, which aggregates local and cross-region evidence through forgery queries and learns polarity-discriminative representations via contrastive alignment with forensic descriptions and mined opposite-polarity hard negatives, thereby mitigating concept collapse at the representation level.

\noindent\textbf{Concept-Level Supervision.}
To provide fine-grained concept supervision, we construct image-sentence pairs from deepfake explanation datasets, including VLFFD \cite{sun2025vlfdd}, FakeClue \cite{wen2025fakevlm}, DD-VQA \cite{zhang2024ddvqa} and ExDDV \cite{hondru2026exddv}, retaining only FF++ images \cite{rossler2019ff++} and splitting explanations into single-concept sentences.
For each image $I_i$, we randomly sample up to $M$ associated sentences, padding and masking shorter sequences during training.
To improve polarity discrimination, we further mine semantically similar but opposite-polarity hard negatives \cite{singh2024learn,alhamoud2025vision,yuksekgonul2022and}.
Specifically, we partition all sentences into positive- and negative-polarity pools. For each description associated with $I_i$, we retrieve its most cosine-similar sentence from the opposite-polarity pool and select the highest-scoring sentence as the hard negative.
All sentences are encoded as $\mathbf{s}=f_t(S)$.

\noindent \textbf{Forgery Query Representation.}
Global image embedding may obscure forensic cues arising from localized manipulations or cross-region inconsistencies \cite{cheng2025cospy,yan2024aide,gao2026fakereasoning}.
To capture such evidence, we introduce learnable forgery queries that adaptively aggregate patch-level features through cross-attention.
Given an image $I_i$, the visual encoder extracts patch embeddings $\mathbf{H}_i \in \mathbb{R}^{N_p \times d}$.
The forgery queries $\mathbf{Q}^{0} \in \mathbb{R}^{N_q \times d}$ are updated through $L$ cross-attention
layers, with image patch features $\mathbf{H}_i$ serving
as keys and values:
\begin{align}
\widetilde{\mathbf{Q}}_i^{(l)}
&=
\mathbf{Q}_i^{(l-1)}
+
\operatorname{MHAtt}
\left(
\mathbf{Q}_i^{(l-1)},
\mathbf{H}_i,
\mathbf{H}_i
\right), \\
\mathbf{Q}_i^{(l)}
&=
\widetilde{\mathbf{Q}}_i^{(l)}
+
\operatorname{FFN}
\left(
\widetilde{\mathbf{Q}}_i^{(l)}
\right).
\end{align}
The final query representations are denoted as
$\mathbf{Q}_i=\mathbf{Q}_i^{(L)}$.

\noindent\textbf{Polarity-Aware Contrastive Learning.}
To align forgery queries with forensic descriptions,
we aggregate query-sentence similarities using
log-sum-exp \cite{calafiore2019log}:
$
sim(\mathbf{Q}_i,\mathbf{s})
=
\log\sum_{r=1}^{N_q}
\exp\left(
\operatorname{cos}(\mathbf{q}_{i,r},\mathbf{s})
\right),
$
where $\mathbf{q}_{i,r}$ is the $r$-th query embedding.
This aggregation emphasizes the queries most
relevant to each description.
Let $\mathcal{P}_i$ denote the positive sentence
embeddings associated with image $I_i$,
$\mathcal{N}_i$ the negative sentence embeddings
from other images in the batch, and
$\mathcal{H}_i$ the mined opposite-polarity
hard negatives.
The multi-positive InfoNCE loss
\cite{chen2020infonce} is defined as:
\begin{equation}
\label{eq:alignment_loss}
L_A
=
-\frac{1}{B}\sum_{i=1}^{B}
\log
\frac{
\sum_{\mathbf{s}\in\mathcal{P}_i}
\exp\left(sim(\mathbf{Q}_i,\mathbf{s})\right)
}{
\sum_{\mathbf{s}\in
\mathcal{P}_i\cup\mathcal{N}_i\cup\mathcal{H}_i}
\exp\left(sim(\mathbf{Q}_i,\mathbf{s})\right)
}.
\end{equation}

\begin{table*}[t]
\small
\centering
\caption{Comparison of video-level AUC on DeepfakeBench\cite{yan2023deepfakebench} and DF40 \cite{yan2024df40}. The best and second-best results are highlighted in bold and underlined, respectively. $^{*}$ denotes models trained on FF++; $^{\dagger}$ denotes using official weights trained on FF++; and $^{\ddagger}$ denotes using official weights trained on other datasets.}
\resizebox{\textwidth}{!}{%
\begin{tabular}{l c c c c c c c c c c c c}
\toprule
\multirow{2}{*}{Method}
& \multicolumn{7}{c}{DeepfakeBench}
& \multicolumn{5}{c}{DF40} \\
\cmidrule(lr){2-8} \cmidrule(lr){9-13}
& FF++ & CDF-v1 & CDF-v2 & DFDC & DFDCP & UADFV & AVG
& FS & FR & EFS & FE & AVG \\
\midrule
\addlinespace[1pt]
\multicolumn{13}{l}{\textit{Baselines}} \\
\addlinespace[1pt]

CLIP-Linear~\cite{radford2021clip}$^{*}$
& 0.895 & 0.752 & 0.777 & 0.755 & 0.755 & 0.942 & 0.813
& 0.817 & 0.774 & \textbf{1.000} & 0.968 & 0.890 \\

CLIP-CBM$^{*}$
& 0.855 & 0.768 & 0.768 & 0.755 & 0.751 & 0.965 & 0.810
& 0.822 & 0.766 & \underline{0.998} & 0.970 & 0.889 \\

\midrule
\addlinespace[1pt]
\multicolumn{13}{l}{\textit{Traditional Detectors}} \\
\addlinespace[1pt]

ProDet~\cite{cheng2024prodet}$^{\dagger}$
& 0.984 & 0.944 & 0.926 & 0.775 & 0.828 & \underline{0.987} & 0.907
& \underline{0.994} & 0.830 & 0.960 & 0.902 & 0.922 \\

LSDA~\cite{yan2024lsda}$^{*}$
& 0.929 & 0.858 & 0.911 & 0.770 & \textbf{0.926} & 0.916 & 0.885
& 0.890 & 0.779 & 0.789 & 0.836 & 0.824 \\

Effort~\cite{yan2024effort}$^{\dagger}$
& 0.981 & \underline{0.959} & 0.956 & 0.843 & 0.909 & 0.963 & \underline{0.935}
& 0.947 & 0.774 & 0.992 & 0.972 & 0.921 \\

DiCoME~\cite{kang2026dicome}$^{\dagger}$
& 0.990 & 0.933 & \underline{0.977} & 0.882 & 0.860 & 0.964 & 0.934
& 0.974 & 0.871 & 0.971 & 0.968 & \underline{0.946} \\

ForensicConcept~\cite{zhou2026forensicconcept}$^{*}$
& \underline{0.995} & 0.888 & 0.908 & \underline{0.886} & 0.909 & 0.978 & 0.927
& 0.975 & \underline{0.936} & 0.961 & 0.902 & 0.943 \\

\midrule
\addlinespace[1pt]
\multicolumn{13}{l}{\textit{Explainable Detectors}} \\
\addlinespace[1pt]

M2F2-Det~\cite{guo2025m2f2}$^{\dagger}$
& 0.963 & 0.699 & 0.760 & 0.728 & 0.709 & 0.965 & 0.804
& 0.885 & 0.878 & 0.993 & 0.947 & 0.926 \\

LVLM-DFD~\cite{yu2025lvlm}$^{\ddagger}$
& 0.971 & \textbf{0.960} & 0.899 & 0.771 & 0.867 & 0.984 & 0.909
& 0.822 & 0.582 & 0.875 & 0.756 & 0.759 \\

X2-DFD~\cite{chen2024x2dfd}$^{\dagger}$
& 0.936 & 0.899 & 0.957 & 0.857 & \underline{0.910} & 0.985 & 0.924
& 0.865 & 0.568 & 0.903 & 0.902 & 0.809 \\

FakeVLM~\cite{wen2025fakevlm}$^{\ddagger}$
& 0.987 & 0.924 & 0.906 & 0.815 & 0.832 & 0.960 & 0.904
& 0.910 & 0.852 & 0.992 & \underline{0.976} & 0.932 \\

Veritas~\cite{tan2025veritas}$^{\ddagger}$
& 0.958 & 0.629 & 0.616 & 0.846 & 0.734 & 0.658 & 0.740
& 0.972 & \textbf{0.979} & 0.974 & 0.849 & 0.943 \\

DF-CBM~\cite{tsoumplekas2026dfcbm}$^{\dagger}$
& 0.881 & 0.909 & 0.893 & 0.760 & 0.816 & 0.985 & 0.874
& 0.913 & 0.722 & 0.966 & 0.807 & 0.852 \\

\midrule
\rowcolor{gray!8}
ConFD
& \textbf{0.999} & 0.922 & \textbf{0.979} & \textbf{0.892} & 0.899 & \textbf{0.989} & \textbf{0.947}
& \textbf{0.995} & 0.875 & 0.978 & \textbf{0.977} & \textbf{0.956} \\
\bottomrule
\end{tabular}
}
\vspace{-0.4cm}
\label{tab:detection}
\end{table*}

\subsection{Concept Relation Modeling}

Forensic concepts exhibit distinct relationships: concepts describing the same region, attribute, and polarity form semantically related evidence, while opposite-polarity concepts conflict.
Existing CBMs primarily treat concepts independently or model general dependencies through implicit interactions, hierarchies, or graphs \cite{vandenhirtz2024stochastic,panousis2024cfcbm,raman2024understanding,barbiero2024relational,dominici2024causal,de2025causally},
without explicitly accounting for forensic concepts.
To address this limitation, we propose Concept Relation Modeling, which organizes related concepts into evidence groups, aggregates their activations with learnable weights, and imposes a mutual-exclusion constraint to suppress conflicting evidence, enabling structured reasoning.

\noindent\textbf{Concept $\rightarrow$ Group $\rightarrow$ Class Reasoning Chain.}
Given the forgery queries $\mathbf{Q}_i$ learned by PCA, we compute the concept activation by aggregating its query-level similarities:
$a_{i,j}=\operatorname{sim}(\mathbf{Q}_i,\mathbf{t}_j).$
Unlike Eq.~\eqref{eq:activation}, which relies on global image features, this formulation captures fine-grained forensic evidence through forgery queries.
Following the predefined grouping in FF-Concept, let $G_k=\{j\mid \operatorname{ID}_j=k\}$ denote the indices of concepts in the $k$-th evidence group, where $k=1,\ldots,N_g$.
We aggregate their activations using learnable concept weights:
\begin{equation}
\label{eq:group_activation}
g_{i,k}
=
\operatorname{softmax}
\left(\mathbf{w}^{c}_{G_k}\right)^{\top}
\mathbf{a}_{i,G_k},
\end{equation}
where $\mathbf{w}^{c}\in\mathbb{R}^{N_c}$ is initialized with ones, and $\mathbf{w}^{c}_{G_k}$ and $\mathbf{a}_{i,G_k}$ denote the weights and activations of concepts in $G_k$.
The group-wise softmax normalizes concept weights within each group, avoiding scale differences caused by group size.
The group activations $\mathbf{g}_i=[g_{i,1},\ldots,g_{i,N_g}]^{\top}$ are mapped to class logits:
\begin{equation}
\label{eq:group_classification}
\mathbf{z}_i
=
\operatorname{softplus}(\mathbf{W}^{g})
\mathbf{g}_i/\theta,
\end{equation}
where $\mathbf{W}^{g}\in\mathbb{R}^{2\times N_g}$ denotes classifier weights, $\operatorname{softplus}(\cdot)$ enforces non-negative weights, and $\theta$ is a scaling factor.
We use the cross-entropy loss $L_{\mathrm{CE}}$ to optimize detection task.

\noindent\textbf{Mutual Exclusion Constraint.}
While group-wise aggregation integrates related concepts, mutually exclusive evidence may still be activated simultaneously.
To discourage such conflicts, we introduce a mutual exclusion constraint.
Let $\mathcal{E}$ denote the set of mutually exclusive group pairs $(k,k')$ sharing same region and attribute but having opposite polarities.
We penalize their joint activation as:
\begin{equation}
\label{eq:exclude}
L_{\text{exclude}}
=
\frac{1}{|\mathcal{E}|}
\sum_{(k,k')\in\mathcal{E}}
\max\left(0,\,g_{i,k}g_{i,k'}\right).
\end{equation}
This constraint assigns larger penalties to stronger co-activations of conflicting groups, encouraging more coherent forensic evidence. The group-level representation also provides interpretable units for expert intervention.

\begin{table*}[t]
\small
\centering
\captionsetup{skip=2pt}
 \renewcommand{\arraystretch}{0.9}
\caption{Comparison of explanation performance.
Inference latency is reported in milliseconds (ms).
The best and second-best reported results are highlighted in bold and underlined, respectively.}
\label{tab:explanation}
\begin{tabular}{l c| c c c |c c c |c c c}
\toprule
\multirow{2}{*}{Method}
& \multirow{2}{*}{Venue}
& \multirow{2}{*}{AUC$\uparrow$}
& \multirow{2}{*}{Rep.$\downarrow$}
& \multirow{2}{*}{Lat.$\downarrow$}
& \multicolumn{3}{c}{GPT Evaluation}
& \multicolumn{3}{c}{Human Evaluation} \\
\cmidrule(lr){6-8}\cmidrule(lr){9-11}
& & & &
& VG$\uparrow$ & FR$\uparrow$ & GFS$\uparrow$
& VG$\uparrow$ & FR$\uparrow$ & GFS$\uparrow$ \\
\midrule
M2F2-Det~\cite{guo2025m2f2} & CVPR'25 & 0.804 & 0.7502 & 2280
& \underline{0.6500} & 0.2649 & 0.0989
& 0.6167 & 0.5993 & 0.2976 \\

LVLM-DFD~\cite{yu2025lvlm} & ICML'25 & 0.909 & 0.8218 & 7775
& 0.3543 & 0.8642 & 0.2655
& 0.4167 & \underline{0.9583} & 0.3854 \\

X2-DFD~\cite{chen2024x2dfd} & NeurIPS'25 & \underline{0.924} & 0.5885 & 7650
& 0.5314 & 0.7954 & \underline{0.3713}
& 0.6155 & 0.7823 & \underline{0.4939} \\

FakeVLM~\cite{wen2025fakevlm} & NeurIPS'25 & 0.904 & 0.8699 & 2820
& 0.4635 & 0.8229 & 0.3271
& \underline{0.6254} & 0.7232 & 0.2866 \\

Veritas~\cite{tan2025veritas} & ICLR'26 & 0.740 & \underline{0.5629} & 3747
& 0.5871 & \underline{0.8766} & 0.3218
& 0.5627 & 0.8663 & 0.3931 \\
\midrule
CLIP-CBM & - & 0.810 & 0.7458 & \textbf{13.74}
& 0.3071 & 0.7225 & 0.1558
& 0.4542 & 0.8000 & 0.2797 \\

DF-CBM~\cite{tsoumplekas2026dfcbm} & ECCVW'26 & 0.874 & 0.6734 & 73.03
& 0.3483 & \textbf{0.9547} & 0.3168
& 0.4062 & \textbf{0.9896} & 0.2760 \\
\midrule
\rowcolor{gray!8}
ConFD & Ours & \textbf{0.947} & \textbf{0.5511} & \underline{14.10}
& \textbf{0.6577} & 0.7950 & \textbf{0.4194}
& \textbf{0.7227} & 0.8923 & \textbf{0.5839} \\
\bottomrule
\end{tabular}
\vspace{-0.4cm}
\end{table*}

\begin{table}[t]
\centering
\captionsetup{skip=2pt}
\caption{Comparison of intervention strategies.}
\label{tab:intervention}
\resizebox{\columnwidth}{!}{%
\begin{tabular}{l|cccc}
\toprule
Strategy & ACC$\uparrow$ & $\Delta$ACC$\uparrow$
& Correct$\uparrow$ & Error$\downarrow$ \\
\midrule
No Intervention
& 0.817 & -- & -- & -- \\
Random Intervention
& 0.814 & $-0.003$ & 0.33 & \textbf{0.67} \\
TOP-Activation Intervention
& 0.811 & $-0.006$ & 4.67 & 5.33 \\
\midrule
\rowcolor{gray!8}
Expert-Guided Intervention
& \textbf{0.858} & $\mathbf{+0.042}$
& \textbf{6.33} & 1.33 \\
\bottomrule
\end{tabular}%
}
\vspace{-0.6cm}
\end{table}

\subsection{Training and Inference}
ConFD adopts a two-stage training strategy.
In concept activation stage, we employ PCA to learn fine-grained, polarity-discriminative forensic representations under the contrastive alignment loss $L_A$.
In concept decision stage, we freeze the parameters learned in the activation stage and optimize the concept aggregation weights and group-to-class classifier with $L_D=L_{\mathrm{CE}}+L_{\mathrm{exclude}}$, combining detection supervision with regularization against conflicting evidence.
During inference, ConFD derives predictions through the \textit{concept $\rightarrow$ group $\rightarrow$ class} reasoning chain, enabling interpretable and intervenable predictions.

\section{Experiment}

\subsection{Setting}

\noindent \textbf{Datasets.}
For the activation stage, we construct image-sentence pairs from four deepfake explanation datasets \cite{sun2025vlfdd,wen2025fakevlm,hondru2026exddv,zhang2024ddvqa},
retaining only FF++ images.
For the decision stage, we train on FF++ and evaluate on DeepfakeBench~\cite{yan2023deepfakebench} and DF40~\cite{yan2024df40}.
Restricting both training stages to FF++ images ensures a consistent training domain with FF++-trained detection baselines.
We construct a subset of FF-Concept by uniformly sampling 1,000 positive concepts and 1,000 negative concepts proportional to group size, excluding groups with fewer than five concepts.

\noindent \textbf{Implementation Details.}
We adopt CLIP-L/14~\cite{radford2021clip} as the VLM backbone, which can be replaced by other VLMs.
During the activation stage, both encoders are frozen, with LoRA adapters (rank $r=32$, scaling factor $\alpha=64$) applied to the last 18 layers of the visual encoder.
We employ $N_q=16$ forgery queries and $L=2$ cross-attention layers.
For each image, we sample up to $M=5$ positive descriptions.
During the decision stage, only the concept weights and classifier are optimized, with logits scaled by $\theta=\sqrt{N_c}$.

\subsection{Comparison on Detection Task}
Table~\ref{tab:detection} compares ConFD with linear and concept bottleneck baselines, traditional detectors, and explainable detectors on DeepfakeBench~\cite{yan2023deepfakebench} and DF40~\cite{yan2024df40} using video-level AUC.
Trained exclusively on FF++ images~\cite{rossler2019ff++} in both stages, ConFD achieves the highest average AUCs of 0.947 and 0.956 on the two benchmarks, outperforming the strongest traditional detectors by 1.2 and 1.0 percentage points.
It ranks first on four of the six DeepfakeBench \cite{yan2023deepfakebench} datasets and two DF40 \cite{yan2024df40} manipulation categories (FS and FE).
While traditional detectors offer competitive accuracy without explainable decision-making path, existing explainable detectors generally lag behind the strongest traditional baselines in average performance.
In contrast, ConFD combines strong detection performance across datasets and manipulation types with an explicit \textit{concept $\rightarrow$ group $\rightarrow$ class} reasoning chain, making the prediction accessible for inspection and intervention.

\begin{figure*}
    \centering
     \captionsetup{skip=2pt}
    \includegraphics[width=\textwidth]{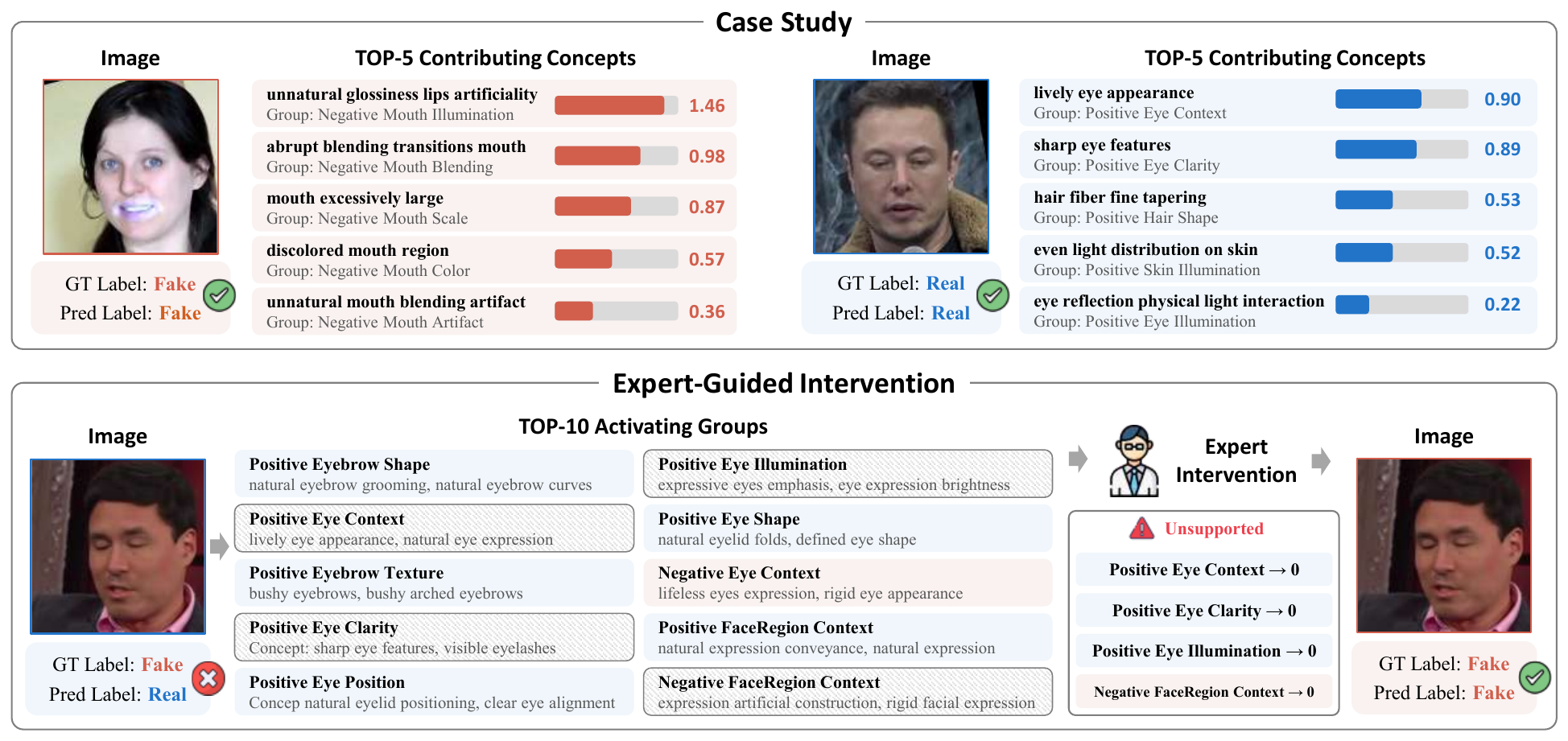}
\caption{Qualitative examples of (a) concept-level explanations and (b) expert-guided intervention to correct misclassified predictions.}
    \label{fig:case}
\vspace{-0.4cm}
\end{figure*}

\subsection{Comparison on Explanation Task}
\label{sec:exp-explanation}

\subsubsection{Evaluation Metrics.}
A meaningful forensic claim should be visually grounded, relevant to authenticity assessment, and consistent with the predicted class, rather than relying on generic or repetitive claims.
To this end, we design following metrics:
\textbf{(1) GPT-assisted Evaluation.}
We employ GPT-5.6 Sol to evaluate three complementary aspects of explanation quality.
Visual Grounding measures whether claims are supported by visual evidence, while Forensic Relevance assesses their relevance to authenticity assessment.
Both metrics are scored on a 0/1/2 scale, normalized to $[0,1]$, and averaged across claims.
Grounded Forensic Support further measures whether visually grounded and forensically relevant claims support the predicted class:
\begin{equation}
\label{eq:explanation_metrics}
\mathrm{GFS}
=
\frac{1}{4n}
\sum_{\ell=1}^{n}
u^{\mathrm{VG}}_{\ell}
u^{\mathrm{FR}}_{\ell}
\mathbf{1}[\delta_{\ell}=\hat{y}],
\end{equation}
where $n$ is the number of claims,
$u^{\mathrm{VG}}_{\ell},u^{\mathrm{FR}}_{\ell}
\in\{0,1,2\}$ are evaluation scores,
and $\delta_{\ell}\in\{0,1,\varnothing\}$
indicates the real, fake, or neutral evidence direction.
\noindent \textbf{(2) Repetition.}
We quantify semantic repetition using the pairwise cosine similarity of CLIP-L/14 claim embeddings within each predicted class, with equal weighting across classes.
\noindent \textbf{(3) Human Evaluation.}
Three multimedia forensics experts independently evaluate using the same VG, FR, and GFS criteria, blinded to GPT assessments and each other's ratings.
\noindent \textbf{(4) Inference Latency.}
We measure batch-1 inference latency on an NVIDIA A800 GPU.

\subsubsection{Results.}
We evaluate ConFD against five MLLM-based detectors and two concept bottleneck baselines on DeepfakeBench~\cite{yan2023deepfakebench}, sampling 10 real and 10 fake images from distinct videos per dataset.
MLLM explanations are decomposed into atomic visual claims, excluding conclusions and prompt text.
DF-CBM retains concepts with predicted probabilities above 0.5, while CLIP-CBM selects the Top-10 concepts by class contribution.
ConFD employs Top-10 concepts selected by the Top-K Selection Algorithm (detailed in Appendix) that considers both concept-level and group-level contributions.
For CLIP-CBM and ConFD, each claim includes the concept name and description.
As shown in Table~\ref{tab:explanation}, existing explainable methods struggle to balance visual grounding, forensic relevance, and decision consistency.
In contrast, ConFD achieves the highest VG and GFS in both GPT-assisted and human evaluations, outperforming the strongest baselines in GFS by 0.0481 and 0.0900.
It also yields the lowest explanation repetition (0.5511) with low inference latency (14.10ms).

\subsection{Intervention Study}
Beyond explanation quality, we investigate whether ConFD's interpretable representations enable human experts to refine model decisions by intervening on unreliable evidence.
Using the same subset as the explanation experiment, we present the TOP-10 activated groups for each image, each with its TOP-2 contributing concepts.
Three multimedia forensics experts independently identify visually unsupported groups and suppress their activations to zero.
We compare expert-guided intervention with Random and Top-Activation Interventions, which suppress randomly selected and highest-activating groups, matching the number suppressed by each expert.
As shown in Table~\ref{tab:intervention}, expert-guided intervention improves ACC from 0.817 to 0.858.
Experts correct 6.33 predictions while introducing only 1.33 errors on average.
In contrast, Random and Top-Activation interventions reduce ACC by 0.003 and 0.006.

\begin{table}[t]
\small
\centering
 \captionsetup{skip=2pt}
 \renewcommand{\arraystretch}{0.8}
\caption{Ablation study on components.}
\label{tab:ablation_stage}
\resizebox{\columnwidth}{!}{%
\begin{tabular}{ccc|cc|cc}
\toprule
CBM & PCA & CRM & AUC$\uparrow$ & GFS$\uparrow$ & CC@5$\downarrow$ & CC@10$\downarrow$ \\
\midrule
$\times$ & $\times$ & $\times$ & 0.813 & N/A & N/A & N/A \\
$\times$ & $\checkmark$ & $\times$ & \textbf{0.948} & N/A & N/A & N/A \\
$\checkmark$ & $\times$ & $\times$ & 0.810 & 0.1558 & 0.7342 & 0.7196 \\
$\checkmark$ & $\checkmark$ & $\times$ & 0.940 & 0.3865 & \textbf{0.1848} & \textbf{0.2216} \\
\midrule
\rowcolor{gray!8}
$\checkmark$ & $\checkmark$ & $\checkmark$ & 0.947 & \textbf{0.4194} & 0.2265 & 0.2507 \\
\bottomrule
\end{tabular}%
}
\vspace{-0.4cm}
\end{table}

\begin{table}[t]
\small
\centering
 \captionsetup{skip=2pt}
 \renewcommand{\arraystretch}{0.8}
\caption{Ablation study on PCA.}
\label{tab:ablation_pca}
\resizebox{\columnwidth}{!}{%
\begin{tabular}{ccc|cc|cc}
\toprule
LoRA & Query & Neg. & AUC$\uparrow$ & GFS$\uparrow$ & CC@5$\downarrow$ & CC@10$\downarrow$ \\
\midrule
$\checkmark$ & $\times$ & $\times$ & 0.913 & 0.3553 & 0.1665 & 0.2031 \\
$\times$ & $\checkmark$ & $\times$ & 0.890 & 0.3739 & 0.2061 & 0.2382 \\
$\checkmark$ & $\checkmark$ & $\times$ & 0.932 & 0.3996 & \textbf{0.1358} & \textbf{0.1661} \\
\midrule
\rowcolor{gray!8}
$\checkmark$ & $\checkmark$ & $\checkmark$ & \textbf{0.947} & \textbf{0.4194} & 0.2265 & 0.2507 \\
\bottomrule
\end{tabular}%
}
\vspace{-0.4cm}
\end{table}

\begin{table}[t]
\small
\centering
 \captionsetup{skip=2pt}
 \renewcommand{\arraystretch}{0.8}
\caption{Ablation study on CRM.}
\label{tab:ablation_crm}
\begin{tabular}{cc|cc|cc}
\toprule
Group & $L_{\text{exclude}}$ & AUC$\uparrow$ & GFS$\uparrow$ & CC@5$\downarrow$ & CC@10$\downarrow$ \\
\midrule
$\times$ & $\times$ & 0.940 & 0.3865 & \textbf{0.1848} & \textbf{0.2216} \\
$\checkmark$ & $\times$ & 0.942 & 0.3955 & 0.2330 & 0.2583 \\
\midrule
\rowcolor{gray!8}
$\checkmark$ & $\checkmark$ & \textbf{0.947} & \textbf{0.4194} & 0.2265 & 0.2507 \\
\bottomrule
\end{tabular}%
\vspace{-0.4cm}
\end{table}

\subsection{More Analysis}

\textbf{Case Study.}
Figure~\ref{fig:case} illustrates ConFD's concept-level explanations in (a) and how expert intervention corrects a misclassification by suppressing unsupported evidence in (b).

\noindent \textbf{Ablation Study.}
\textbf{(1) Components.}
Table~\ref{tab:ablation_stage} shows that PCA improves both detection performance and evidence quality, substantially mitigating concept collapse.
Notably, the ConFD w/o CRM already achieves competitive AUC, while CRM primarily improves GFS, suggesting that structured reasoning benefits explanation quality.
\textbf{(2) PCA.}
As shown in Table~\ref{tab:ablation_pca}, LoRA adaptation favors detection accuracy, whereas forgery queries provide stronger grounded support.
Their combination improves both while achieving the lowest CC@K.
Interestingly, introducing hard negatives further improves AUC and GFS but increases CC@K, indicating that stronger evidence discrimination does not necessarily yield more diverse concepts.
\textbf{(3) CRM.}
Table~\ref{tab:ablation_crm} shows that group aggregation alone provides modest gains in AUC and GFS but increases CC@K, suggesting that semantic grouping does not inherently prevent repetitive evidence.
The mutual-exclusion constraint further improves AUC and GFS while partially reducing this overlap, supporting its role in mitigating conflicting group activations.

Please refer to Appendix for more details on dataset, evaluation protocol, robustness analyses and ablations.

\section{Conclusion}
In this paper, we propose ConFD, a concept-driven deepfake detection framework that enables structured forensic reasoning based on instance-specific evidence.
Despite its effectiveness, predefined concept relations may not fully capture complex forensic dependencies, while expert-guided intervention requires substantial human effort.
Future work will explore adaptive relation modeling and automated intervention to enhance the flexibility and scalability.

\section*{LLM Usage Statement}
We used OpenAI's Codex to assist with literature review, manuscript polishing, table preparation, and paper formatting. Additionally, Codex was used to support the reproduction and implementation of existing state-of-the-art methods for comparison. The authors independently verified the experimental results and take full responsibility for all scientific claims, implementations, and the final manuscript.

{
    \small
    \bibliographystyle{ieeenat_fullname}
    \bibliography{main}
}

\clearpage
\setcounter{page}{1}
\maketitlesupplementary

\appendix
\section{More Details on FF-Concept}
\subsection{Forensics Standards}
We collect representative forensic standards from multiple regions and organizations, covering both image and video authentication, as detailed in Table \ref{tab:forensic_standards}. Specifically, the collected standards include national and industry standards from China, as well as widely adopted forensic guidelines from international organizations of the United States and Europe. These standards systematically summarize common forensic artifacts. Compared with data-driven annotations, they provide authoritative, domain-specific knowledge curated by forensic experts, with clearly defined terminology and standardized examination procedures.

\begin{table*}[t]
\centering
\small
\resizebox{\textwidth}{!}{%
\begin{tabular}{c c c c c}
\toprule
Region & Organization & Year & Title & Scope \\
\midrule
China & SAC & 2025 & Forged video and image of a person—deepfake examination & Deepfake \\
China & SAC & 2025 & Forged video and image of a person—Explainable feature set for examination & Deepfake \\
China & MOJ & 2023 & Technical specification for forensic authentication of picture & Image \\
China & MOJ & 2023 & Technical specification for forensic examination of manipulated facial image & Deepfake \\
U.S. & SWGDE & 2025 & Best Practices for Image Authentication & Image \\
U.S. & SWGDE & 2024 & Best Practices for Digital Video Authentication & Video \\
Europe & ENFSI & 2021 & Best Practice Manual for Digital Image Authentication & Image \\
\bottomrule
\end{tabular}
}
\caption{Detailed information of collected forensics standards. SAC refers to Standardization Administration of China, MOJ refers to Ministry of Justice of the People’s Republic of China, SWGDE refers to Scientific Working Group on Digital Evidence and ENFSI refers to European Network of Forensic Science Institutes.}
\label{tab:forensic_standards}
\end{table*}

\begin{figure*}
    \centering
    \includegraphics[width=\textwidth]{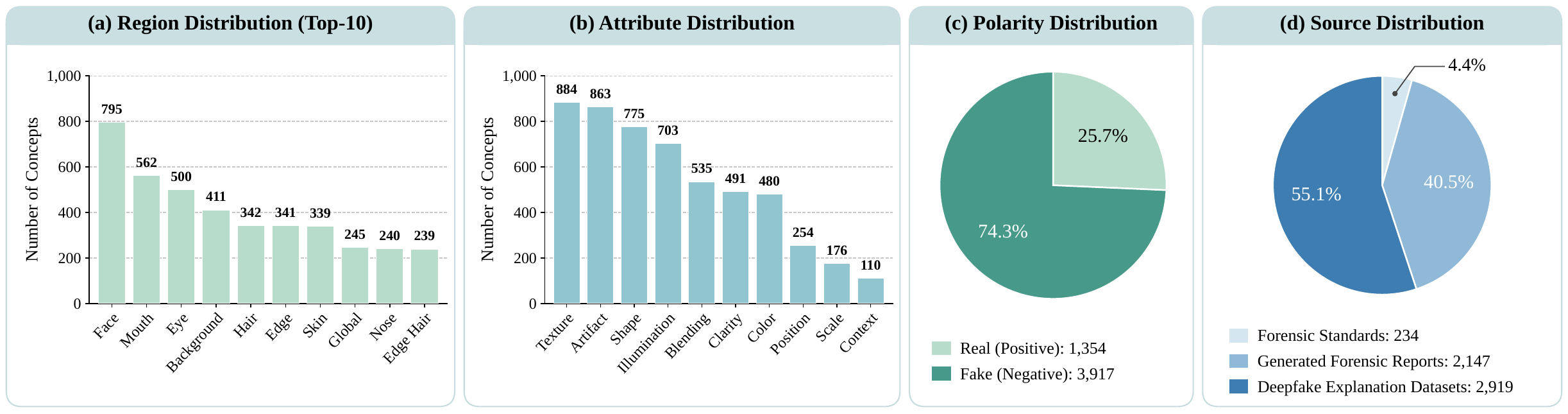}
\caption{Distribution of forensic concepts in FF-Concept.
(a) Top-10 facial regions.
(b) Distribution across visual attributes.
(c) Polarity distribution of authentic (positive) and anomalous (negative) concepts.
(d) Source distribution across forensic standards, generated forensic reports, and deepfake explanation datasets.}
    \label{fig:ffconcept_distribution}
\end{figure*}

 \subsection{Forensic Concept Extraction Prompt}

\begin{figure*}
    \centering
    \includegraphics[width=\textwidth]{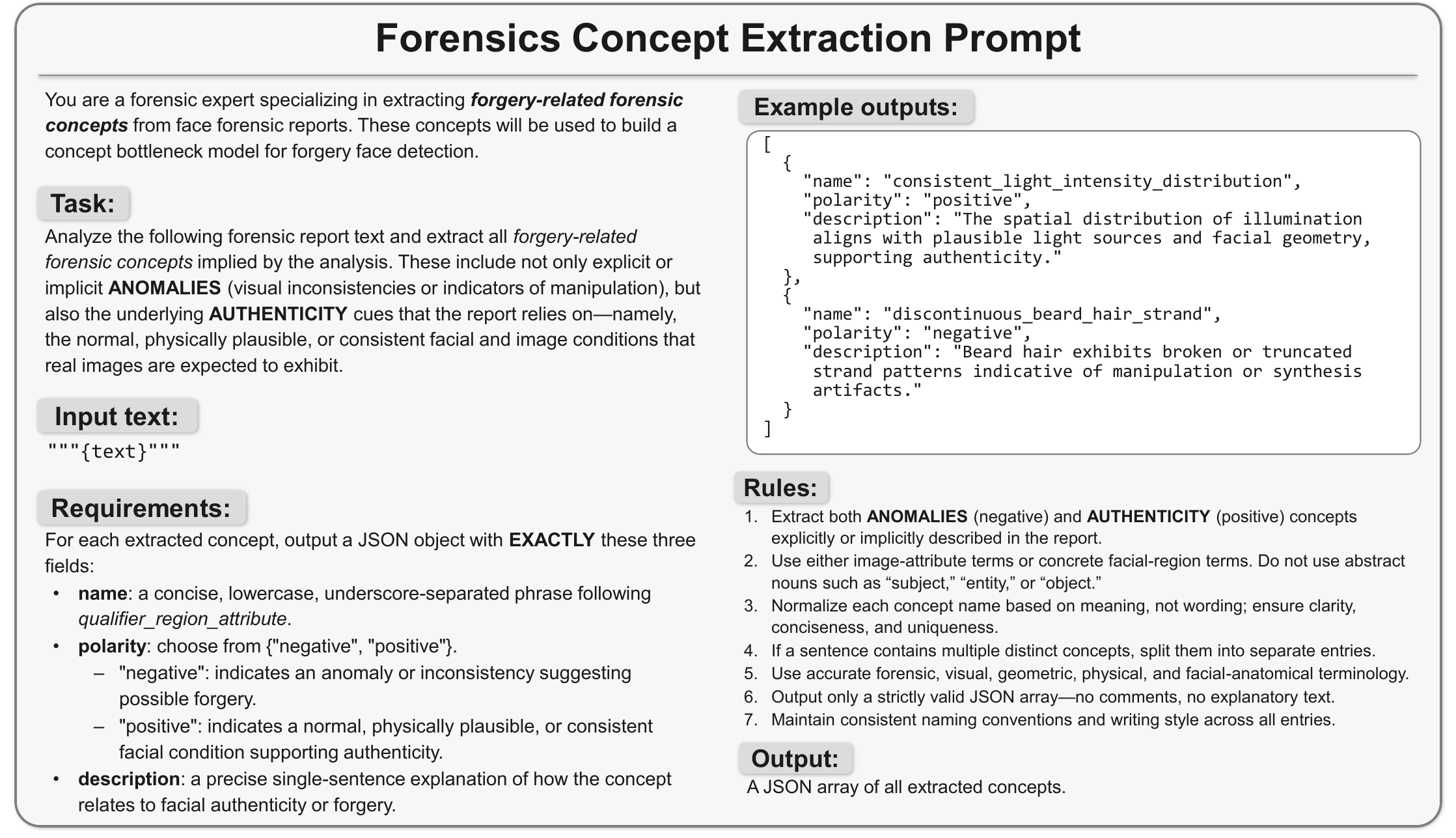}
\caption{Prompt used to extract fine-grained forensic concepts from source texts. The prompt specifies the extraction task, structured output format, and rules for identifying and standardizing both authenticity-supporting and manipulation-related concepts.}
    \label{fig:ffconcept_prompt}
\end{figure*}

To extract fine-grained forensic concepts from source texts, we employ a structured extraction prompt that explicitly considers both manipulation-related anomalies and authenticity-supporting cues, including evidence implicitly described in the reports. The complete extraction prompt is provided in Fig.~\ref{fig:ffconcept_prompt}.
To improve consistency and interpretability, the prompt requires the use of concrete facial regions or observable image attributes, semantic normalization of concept names, and separation of distinct forensic observations. All extracted concepts are returned as structured JSON entries

\subsection{FF-Concept Distribution}

To further analyze the composition of FF-Concept, we present its distributions across facial regions, visual attributes, forensic polarities, and data sources in Fig.~\ref{fig:ffconcept_distribution}.

\noindent\textbf{Region Distribution.} As shown in Fig.~\ref{fig:ffconcept_distribution}(a), facial regions such as \textit{Face} (795), \textit{Mouth} (562), and \textit{Eye} (500) account for the largest numbers of concepts, reflecting the emphasis on visually sensitive facial areas in forensic analysis. Regions such as \textit{Hair}, \textit{Edge}, and \textit{Skin} also exhibit substantial coverage, highlighting the importance of boundary consistency and local texture coherence. Meanwhile, the inclusion of \textit{Background} and \textit{Global} categories extends the concept space beyond facial regions to contextual and holistic visual evidence.

\noindent\textbf{Attribute Distribution.} Fig.~\ref{fig:ffconcept_distribution}(b) shows that \textit{Texture} (884), \textit{Artifact} (863), and \textit{Shape} (775) are the most frequent attributes, indicating a strong emphasis on fine-grained visual patterns and structural characteristics. \textit{Illumination} (703), \textit{Blending} (535), and \textit{Clarity} (491) further capture visual consistency and image quality, while \textit{Color}, \textit{Position}, \textit{Scale}, and \textit{Context} provide complementary evidence across different perceptual levels.

\noindent\textbf{Polarity Distribution.} As illustrated in Fig.~\ref{fig:ffconcept_distribution}(c), FF-Concept contains 1,354 positive concepts (25.7\%) and 3,917 negative concepts (74.3\%). The predominance of negative concepts reflects the diversity of manipulation-related anomalies described in forensic sources. Meanwhile, positive concepts characterize normal and physically plausible visual conditions, providing complementary authenticity-supporting evidence.

\noindent\textbf{Source Distribution.} Fig.~\ref{fig:ffconcept_distribution}(d) summarizes the provenance of FF-Concept, including 234 concepts from forensic standards, 2,147 from generated forensic reports, and 2,919 from deepfake explanation datasets.
Notably, the source counts sum to 5,300, exceeding the 5,271 unique concepts in the final library. This discrepancy arises because semantically duplicate concepts from different sources are merged during deduplication while retaining their original source attributions. Consequently, a single concept may be associated with multiple sources.

\subsection{Concept Quality Assessment}

As described in Sec.~\ref{sec:Concept Normalization}, we employ GPT-5 to filter low-quality concepts during the construction of FF-Concept. To independently assess the effectiveness of this automated quality control process, we randomly sample 50 concepts from the final library of 5,271 concepts for expert evaluation.
Following the three filtering criteria in Sec.~\ref{sec:Concept Normalization}, three experts independently examine each concept for (1) \textit{dynamic descriptions} that require temporal information, (2) \textit{non-visible descriptions} that cannot be verified from a single image, and (3) \textit{explicitly negated descriptions} that describe the absence of visual evidence. Each criterion is evaluated using a binary label indicating whether the corresponding issue is present.
We report the \textbf{Quality Pass Rate (QPR)}, defined as the proportion of sampled concepts that satisfy all three quality criteria, based on the majority vote of the experts for each criterion.

Among the 50 randomly sampled concepts, 46 satisfy all three quality criteria, yielding a Quality Pass Rate (QPR) of 92.0\%.
This result indicates that the majority of concepts retained in FF-Concept are free from dynamic, non-visible, and explicitly negated descriptions, supporting the effectiveness of the GPT-5-based quality control process described in Sec.~\ref{sec:Concept Normalization}.
Overall, the expert evaluation provides independent evidence of the quality of the final concept library while highlighting the remaining limitations of automated quality control.

\section{Implementation Details}
\subsection{Dataset Construction}
For activation stage, we construct image-sentence pairs using deepfake explanation datasets derived from FF++ \cite{rossler2019ff++}, including VLFFD \cite{sun2025vlfdd}, FakeClue \cite{wen2025fakevlm}, DD-VQA \cite{zhang2024ddvqa}, and ExDDV \cite{hondru2026exddv}.
We directly use image-level annotations from VLFFD \cite{sun2025vlfdd} and FakeClue \cite{wen2025fakevlm}, while selecting the frame with the highest image-text similarity for video-level annotations in DD-VQA \cite{zhang2024ddvqa} and ExDDV \cite{hondru2026exddv}.
The resulting dataset contains 13,113 real images with 71,288 sentences and 35,309 fake images with 247,072 sentences. We split the dataset into training and validation sets with a ratio of 9:1.
This large-scale and diverse supervision provides fine-grained semantic signals for learning discriminative and polarity-aware concept representations, which is critical for preventing collapse into coarse patterns.

For decision stage, we follow the widely adopted DeepfakeBench \cite{yan2023deepfakebench} and DF40 \cite{yan2024df40} evaluation protocol. For DeepfakeBench \cite{yan2023deepfakebench}, the model is trained on the FF++ \cite{rossler2019ff++} c23 subset and evaluated on multiple cross-domain benchmarks.
We further evaluate on the latest deepfake dataset DF40 \cite{yan2024df40}. We choose a subset of forgery data generated within the FF++ domain to assess cross-method generalization. Results are reported across four categories: face swapping (FS), face reenactment (FR), entire face synthesis (EFS), and face editing (FE).

\subsection{Training Parameters}
All experiments are conducted on NVIDIA A800 GPUs with the following training configurations. The activation stage is optimized for 20 epochs with a batch size of 128 and a learning rate of $1\times10^{-4}$.
In the decision stage, only concept weights and the classifier are optimized for 50 epochs with a batch size of 512, a learning rate of $5\times10^{-5}$, and a weight decay of $1\times10^{-4}$.

\section{Evaluation Protocols}

\subsection{Details on Human Evaluation.}

The human evaluation is conducted by three experts (master's or doctoral students) specializing in multimedia forensics.
We use the 120 images as the explanation subset, comprising 10 real and 10 fake images from each of the six test datasets in DeepfakeBench \cite{yan2023deepfakebench}.
All three experts independently evaluate the generated explanations using the same criteria as the GPT-assisted evaluation, including Forensic Relevance (FR), Visual Grounding (VG), and Grounded Forensic Support (GFS).

\begin{figure*}
    \centering
    \includegraphics[width=\textwidth]{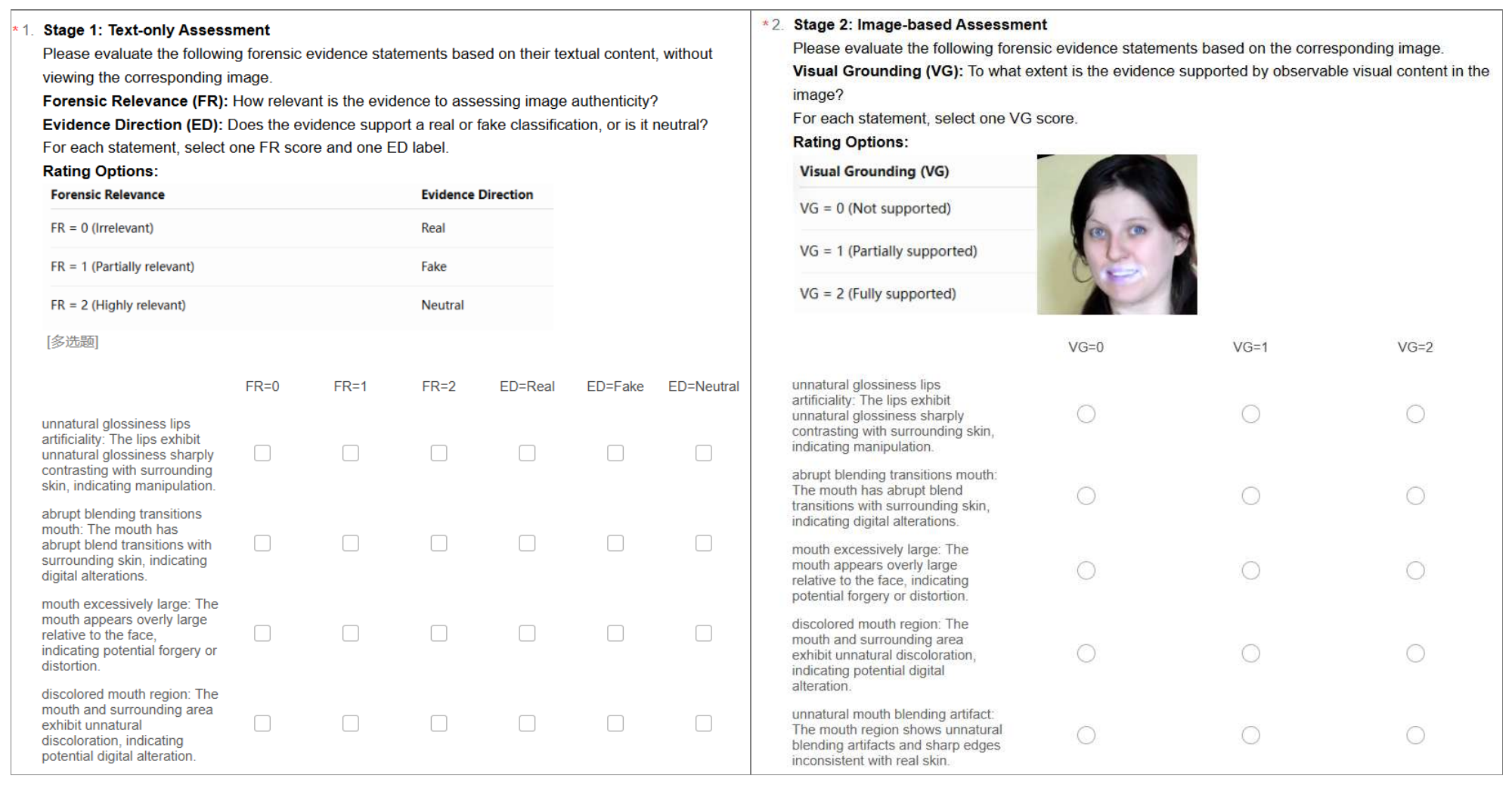}
\caption{Illustration of human evaluation questionnaire.
(a) Text-only assessment, where experts evaluate the forensic relevance (FR) and evidence direction (ED) of each statement without viewing the image.
(b) Image-based assessment, where experts evaluate visual grounding (VG) based on the corresponding image.}
    \label{fig:human_evaluation}
\end{figure*}

To separate semantic assessment from visual verification, the evaluation is conducted in two stages, with screenshots of the evaluation questionnaire shown in Fig.~\ref{fig:human_evaluation}.
In the first stage, experts are presented with the explanation text without access to the corresponding image.
They assess the forensic relevance (FR) of each claim and identify its evidence direction (ED), indicating whether the claim supports a real or fake prediction.
In the second stage, the corresponding image is revealed, and experts assess visual grounding (VG) by determining whether each claim is supported by observable image evidence.
Following the GPT-assisted evaluation protocol, FR and VG are scored on a three-point scale (0, 1, 2).
The GFS score is then computed jointly from FR, VG, and ED using Eq.~\ref{eq:explanation_metrics}, measuring the extent to which visually grounded and forensically relevant claims support the predicted class.
The final human evaluation results are averaged across the three experts.

\begin{table}[t]
    \centering
    \caption{Image-level agreement between GPT-assisted and human evaluations.
    Spearman's measures rank correlation, MAE measures absolute error,
    and Bias indicates the mean signed difference.}
    \label{tab:image_agreement}
    \small
    \setlength{\tabcolsep}{9pt}
    \begin{tabular}{lccc}
        \toprule
        Metric & Spearman $\uparrow$
               & MAE $\downarrow$
               & Bias \\
        \midrule
        VG  & 0.4027 & 0.2010 & $-0.0907$ \\
        FR  & 0.6625 & 0.1510 & $-0.0853$ \\
        GFS & 0.5969 & 0.1760 & $-0.0899$ \\
        \bottomrule
    \end{tabular}
    \vspace{-0.4cm}
\end{table}

\subsection{Consistency Analysis}

To examine the consistency between GPT-assisted and human evaluations,
we conduct an image-level agreement analysis.
We aggregate claim-level scores into VG, FR, and GFS,
using the mean scores of three human annotators as the reference.
We report Spearman's rank correlation, mean absolute error (MAE),
and signed bias to assess ranking consistency and scoring discrepancies.

As shown in Table~\ref{tab:image_agreement},
FR achieves the highest rank correlation ($\rho=0.6625$)
and lowest MAE (0.1510), indicating relatively strong consistency
between GPT-assisted and human evaluations in assessing forensic relevance.
GFS also exhibits a positive correlation ($\rho=0.5969$)
with a lower MAE (0.1760) than VG,
suggesting that GPT can reasonably capture human preferences
in overall forensic evidence support.
In comparison, VG shows weaker correlation ($\rho=0.4027$),
highlighting the challenges of assessing fine-grained visual evidence.
The consistently negative biases indicate that GPT tends to
assign lower scores than human annotators.

\subsection{Hierarchical Top-K Concept Selection.}

Directly selecting the globally Top-$K$ concepts may overrepresent correlated concepts from dominant evidence groups, failing to reflect the hierarchical \textit{concept $\rightarrow$ group $\rightarrow$ class} reasoning structure.
To address this issue, we adopt a hierarchical Top-$K$ selection strategy that considers both group-level and concept-level contributions.
Specifically, the $K$ slots are first allocated across evidence groups proportionally to their contributions to the predicted-class logit, subject to group-capacity constraints.
The continuous allocations are converted into integer quotas using the largest-remainder method.
Within each group, concepts are ranked by their contributions to the predicted class, and the highest-ranked concepts are selected according to the allocated quota.
Finally, the selected concepts are merged and ranked by contribution for explanation generation.

\begin{table}[t]
\centering
\caption{Hierarchical Top-$K$ concept selection.
Concept slots are allocated proportionally to group
contributions under capacity constraints, followed
by within-group selection.}
\label{alg:hierarchical_topk}
\small
\setlength{\tabcolsep}{1.5pt}
\renewcommand{\arraystretch}{1.12}

\begin{tabularx}{\columnwidth}{@{}r>{\raggedright\arraybackslash}X@{}}
\toprule
& \textbf{Input:} Concept activations $\mathbf{a}_i$,
concept weights $\mathbf{w}^c$,
classifier weights $\mathbf{W}^g$,
groups $\{G_k\}_{k=1}^{N_g}$,
predicted class $\hat{y}_i$, and $K$.\\

& \textbf{Output:} Ranked Top-$K$ concept indices
$\mathcal{T}_i^K$.\\
\midrule

1 &
Compute within-group weights:
$\alpha_{k,j}\gets
\frac{\exp(w_j^c)}
{\sum_{h\in G_k}\exp(w_h^c)}$,
$\forall j\in G_k$.\\

2 &
Compute concept contributions:
$\displaystyle
r^c_{i,j}\gets
\operatorname{softplus}(W^g_{\hat{y}_i,k})
\alpha_{k,j}a_{i,j}$,
$\forall j\in G_k$.\\

3 &
Compute group contributions and capacities:
$\displaystyle
s_{i,k}\gets\sum_{j\in G_k}r^c_{i,j}$,
$n_k\gets|G_k|$.\\

4 &
Initialize $\mathcal{A}\gets\{k:n_k>0\}$,
$\widetilde{q}_{i,k}\gets0$,
$R\gets K$.\\

5 &
\textbf{while} $R>0$ \textbf{do}\\

6 &
\quad $\displaystyle
\rho_{i,k}\gets
\frac{R s_{i,k}}
{\sum_{h\in\mathcal{A}}s_{i,h}}$,
$\forall k\in\mathcal{A}$.\\

7 &
\quad $\mathcal{S}\gets
\{k\in\mathcal{A}:\rho_{i,k}\ge n_k\}$.\\

8 &
\quad \textbf{if} $\mathcal{S}=\varnothing$
\textbf{then}
$\widetilde{q}_{i,k}\gets\rho_{i,k}$
for $k\in\mathcal{A}$; \textbf{break}.\\

9 &
\quad $\widetilde{q}_{i,k}\gets n_k$,
$\forall k\in\mathcal{S}$.\\

10 &
\quad $R\gets R-\sum_{k\in\mathcal{S}}n_k$;
$\mathcal{A}\gets\mathcal{A}\setminus\mathcal{S}$.\\

11 &
Set $q_{i,k}\gets
\lfloor\widetilde{q}_{i,k}\rfloor$;
$L\gets K-\sum_k q_{i,k}$.\\

12 &
Allocate the remaining $L$ slots to groups
with $q_{i,k}<n_k$, in descending order of
$\widetilde{q}_{i,k}-q_{i,k}$.\\

13 &
For each $k$ with $q_{i,k}>0$, select the
$q_{i,k}$ highest-contributing concept
indices in $G_k$ as $\mathcal{T}_{i,k}$.\\

14 &
Merge:
$\mathcal{T}_i^K\gets
\bigcup_{k=1}^{N_g}\mathcal{T}_{i,k}$.\\

15 &
Sort $\mathcal{T}_i^K$ by $r^c_{i,j}$
in descending order.\\

\bottomrule
\end{tabularx}
\end{table}

\begin{figure*}[t]
    \centering
    \includegraphics[width=0.98\textwidth]{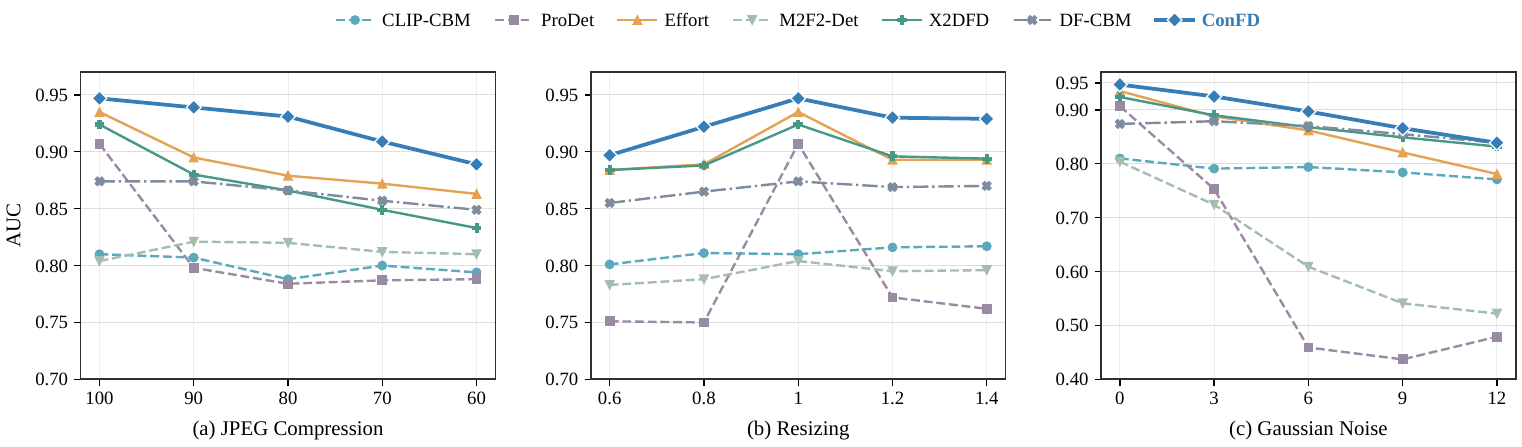}
    \caption{Robustness experiments on JPEG compression, resizing and Gaussian noise.}
    \label{fig:robustness}
    \vspace{-0.4cm}
\end{figure*}

\subsection{Qualitative Case Studies}

\begin{figure*}[t]
    \centering
    \includegraphics[width=\textwidth]{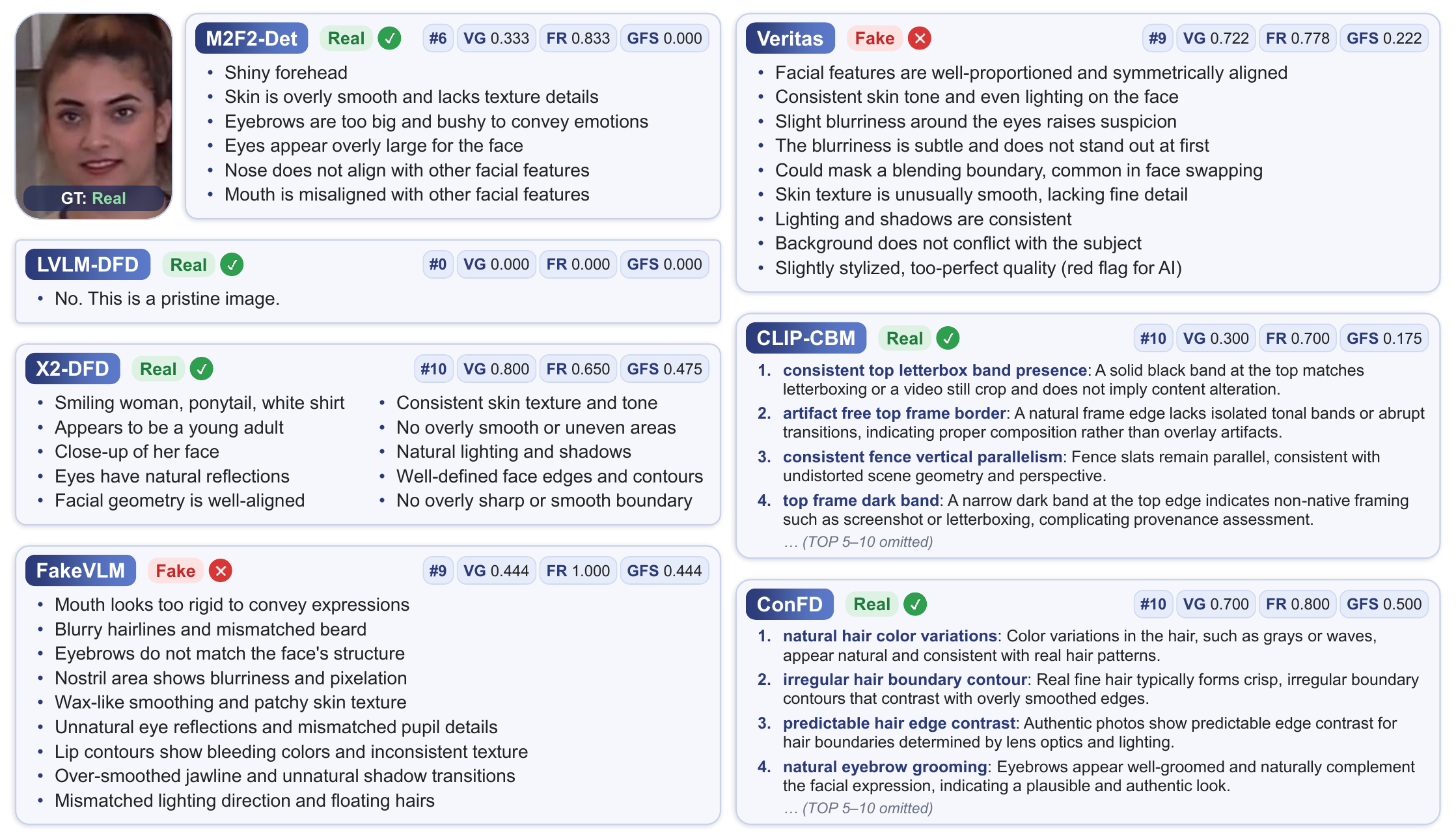}
    \caption{
    Qualitative comparison of model explanations
    on a real image.
    ConFD identifies image-specific authentic
    facial evidence and achieves the highest
    GFS (0.500).
    }
    \label{fig:case_real}
    \vspace{-0.2cm}
\end{figure*}

\begin{figure*}[t]
    \centering
    \includegraphics[width=\textwidth]{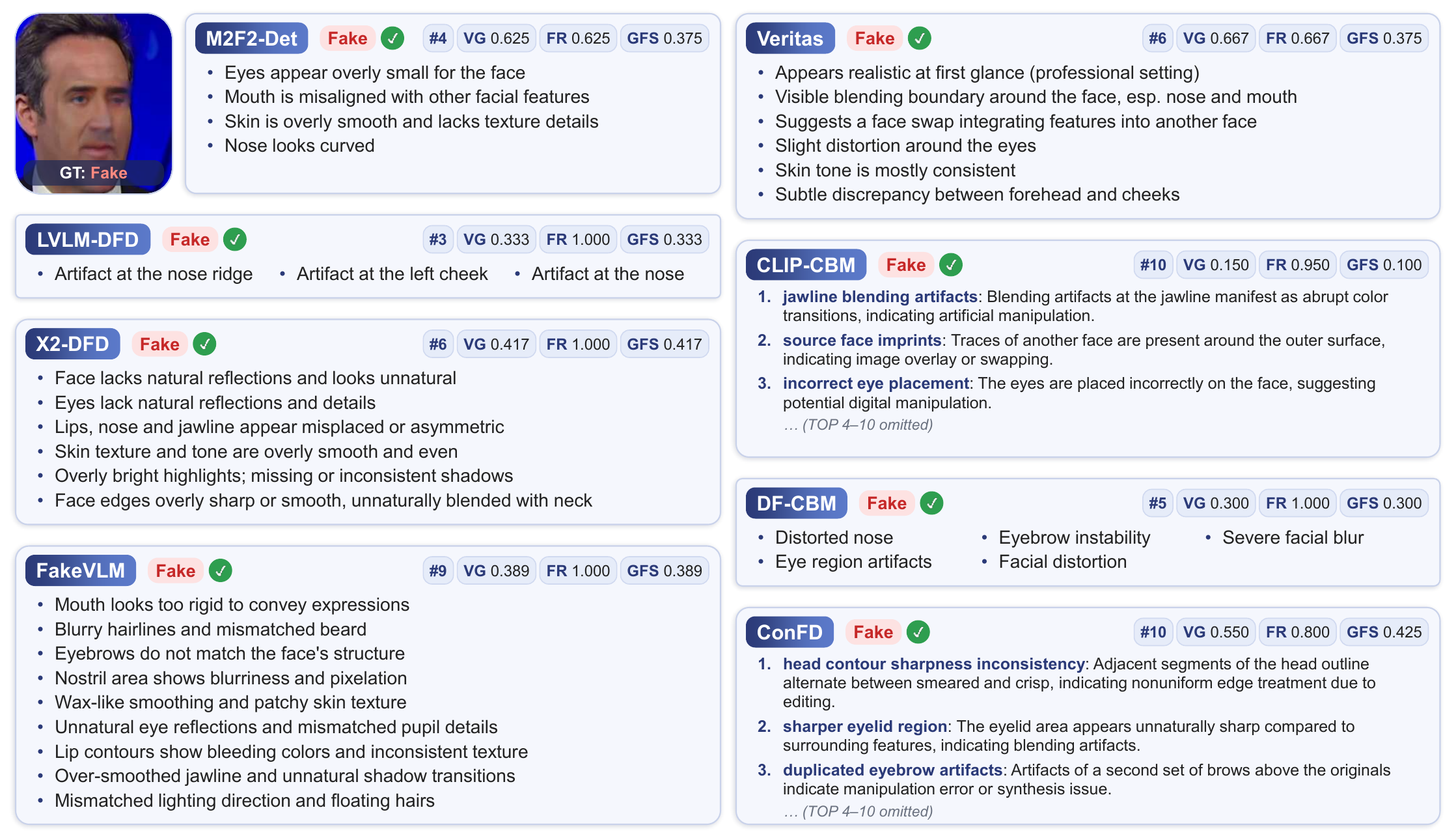}
    \caption{
    Qualitative comparison of model explanations
    on a manipulated image.
    While CLIP-CBM emphasizes generic
    frame-related concepts, ConFD identifies
    localized facial irregularities and
    achieves the highest GFS (0.425).
    }
    \label{fig:case_fake}
\end{figure*}

We present two representative cases in
Figures~\ref{fig:case_real} and~\ref{fig:case_fake}
to qualitatively compare the explanations generated
by different deepfake detectors.
Figure~\ref{fig:case_real} presents a real image
from DFDC.
Most methods correctly classify the image as real,
while FakeVLM and Veritas incorrectly predict it as fake.
Despite making the correct prediction, M2F2-Det
describes several suspicious facial artifacts,
resulting in a GFS of 0.
Similarly, LVLM-DFD provides no substantive
forensic evidence.
Among concept-based methods, CLIP-CBM primarily
activates concepts related to letterboxing and
frame boundaries, which provide limited evidence
of facial authenticity.
In contrast, ConFD identifies image-specific
concepts related to natural hair variations,
hair boundaries, and physically plausible eye
reflections.
Although X2-DFD achieves a higher VG
(0.800 vs.\ 0.700), ConFD obtains the highest
GFS of 0.500, indicating stronger evidence
support for its prediction.

Figure~\ref{fig:case_fake} shows a manipulated image from FaceForensics++.
All eight methods correctly classify the image as fake, but their explanations differ substantially in visual grounding and forensic support.
Although several language-based methods identify potential facial artifacts, their explanations often contain visually ambiguous or unsupported claims.
For instance, Veritas achieves the highest VG of 0.667 but a lower GFS of 0.375, indicating that visual grounding alone does not guarantee effective support for the predicted class.
CLIP-CBM identifies facial blending and alignment anomalies, yet its low VG of 0.150 results in the lowest GFS of 0.100, despite a high FR of 0.950.
In contrast, ConFD provides fine-grained evidence concerning head contour sharpness, eyelid boundaries, and duplicated eyebrow artifacts.

\begin{table}[t]
    \centering
    \caption{Ablation study of different VLM backbones in ConFD.}
    \label{tab:backbone_ablation}
    \small
    \setlength{\tabcolsep}{8pt}
    \begin{tabular}{lccc}
        \toprule
        VLM
        & AUC $\uparrow$
        & CC@5 $\downarrow$
        & CC@10 $\downarrow$ \\
        \midrule
        SigLIP2-L
        & 0.921 & \textbf{0.1680} & \textbf{0.1860} \\
        EVA-CLIP-L/14
        & 0.924 & 0.2320 & 0.2620 \\
        CLIP-L/14
        & \textbf{0.947} & 0.2265 & 0.2507 \\
        \bottomrule
    \end{tabular}
    \vspace{-0.4cm}
\end{table}

\section{More Ablation Study}

\subsection{Ablation on VLM Backbones}

To investigate the generalizability of ConFD across different
vision-language models, we replace the default CLIP-L/14
backbone with SigLIP2-L and EVA-CLIP-L/14.
All variants follow the same training and evaluation protocols,
using only FaceForensics++ for training while retaining
the same FF-Concept library, PCA and CRM modules.
We report the average video-level AUC across six
DeepfakeBench datasets and CC@$K$ to assess concept collapse.

As shown in Table~\ref{tab:backbone_ablation},
ConFD achieves competitive detection performance across
all three backbones.
CLIP-L/14 achieves the highest AUC of 0.947,
outperforming SigLIP2-L and EVA-CLIP-L/14 by
2.6 and 2.3 percentage points, respectively.
Regarding concept collapse, SigLIP2-L achieves
the lowest CC@5 and CC@10, indicating less overlap
among the selected concepts across instances.
Notably, its lower concept overlap does not translate
into superior detection performance, suggesting that
concept diversity alone is insufficient to guarantee
effective forensic discrimination.
Overall, these results demonstrate that ConFD can be
adapted to different VLM backbones, while the choice
of pretrained representations influences both
detection accuracy and concept activation patterns.

\subsection{Ablation on Concept Vocabulary Size}

\begin{figure}[t]
    \centering
    \includegraphics[width=0.4\textwidth]{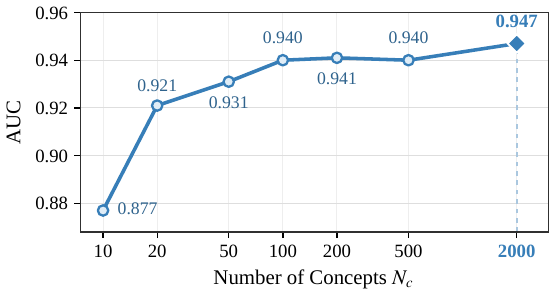}
\caption{Ablation study on concept vocabulary size.
The average video-level AUC generally improves as the number of concepts increases, with substantial gains from 10 to 100 concepts and diminishing improvements beyond 100.}
    \label{fig:ablation_nc}
    \vspace{-0.2cm}
\end{figure}

To investigate the influence of concept vocabulary size on
detection performance, we vary the number of concepts
$N_c$ from 10 to 2,000, while keeping the remaining
architecture and training settings unchanged.
All variants are evaluated under the same protocol,
with the average video-level AUC across six
DeepfakeBench datasets reported in
Fig.~\ref{fig:ablation_nc}.
As shown in Fig.~\ref{fig:ablation_nc}, detection performance
generally improves as the concept vocabulary expands.
Increasing $N_c$ from 10 to 100 substantially improves
AUC from 0.877 to 0.940, suggesting that a limited
concept space may fail to capture sufficiently diverse
forensic evidence.
Beyond 100 concepts, the improvement becomes less
pronounced, with AUC remaining around 0.940 for
vocabulary sizes between 100 and 500.
Further increasing $N_c$ to 2,000 achieves the
highest AUC of 0.947.

\subsection{Ablation on PCA Hyperparameters}

\begin{figure}[t]
    \centering
    \includegraphics[width=0.455\textwidth]{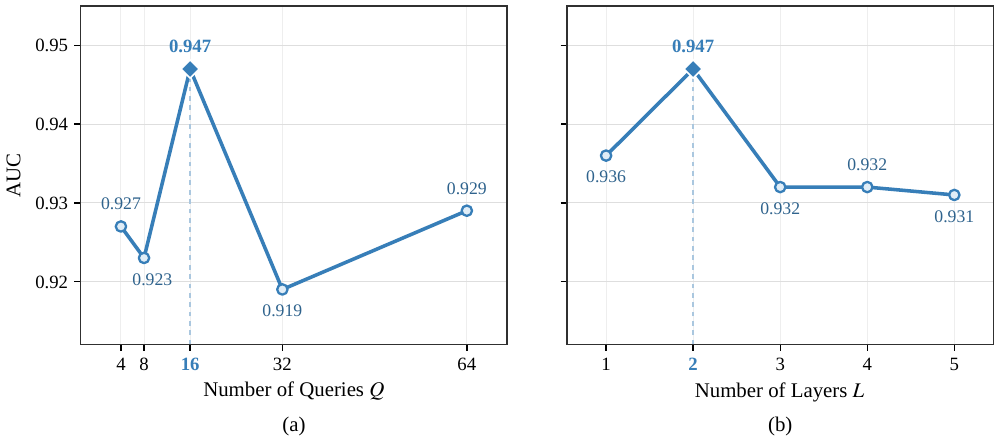}
\caption{Ablation study on PCA hyperparameters.
(a) Effect of the number of forgery queries $N_q$ with
$L=2$ fixed.
(b) Effect of the number of cross-attention layers $L$
with $N_q=16$ fixed.
The best performance is achieved at $N_q=16$ and $L=2$.}
    \label{fig:ablation_ql}
    \vspace{-0.4cm}
\end{figure}

We investigate the sensitivity of the PCA module to two key
hyperparameters: the number of forgery queries $N_q$ and the
number of cross-attention layers $L$.
We vary one parameter at a time while fixing the other
to its default value ($N_q=16$, $L=2$), keeping all other
training and evaluation settings unchanged.
The average video-level AUC across six DeepfakeBench
datasets is reported in Fig.~\ref{fig:ablation_ql}.

As shown in Fig.~\ref{fig:ablation_ql}(a), the detection
performance varies considerably with the number of queries.
Increasing $N_q$ from 4 to 16 improves AUC from 0.927
to 0.947, whereas further increasing $N_q$ to 32
reduces AUC to 0.919.
This suggests that an appropriate number of queries
is important for aggregating discriminative forensic
evidence, while introducing more queries does not
necessarily improve detection performance.
Fig.~\ref{fig:ablation_ql}(b) shows the effect of
cross-attention depth.
Increasing $L$ from 1 to 2 improves AUC from
0.936 to 0.947, suggesting that additional
cross-attention refinement benefits forensic
feature aggregation.
However, deeper configurations ($L=3$--$5$)
yield consistently lower AUC scores of approximately
0.931--0.932.
These results indicate that increasing the depth
of query-based aggregation does not guarantee
better forensic discrimination.
Overall, $N_q=16$ and $L=2$ achieve the best detection
performance among the evaluated configurations,
and are adopted as the default PCA settings.

\section{Robustness Analysis}

To evaluate the robustness of ConFD against common image
perturbations, we conduct experiments under three types of
degradations: JPEG compression, image resizing, and Gaussian
noise. Specifically, we vary the JPEG quality factor from
100 to 60, the resizing scale from 0.6 to 1.4, and the
Gaussian noise level from 0 to 12.
We compare ConFD with six representative baselines:
CLIP-CBM, ProDet, Effort, M2F2-Det, X2-DFD, and DF-CBM.
All methods are evaluated using the average video-level
AUC across six DeepfakeBench datasets.

As shown in Fig.~\ref{fig:robustness}(a), ConFD
consistently outperforms all baselines under different
JPEG compression levels. Although its AUC decreases
from 0.947 to 0.889 as the quality factor drops
from 100 to 60, ConFD maintains a clear advantage
over competing methods, demonstrating its robustness
to compression artifacts.

Under image resizing
(Fig.~\ref{fig:robustness}(b)), ConFD achieves the
highest AUC across all evaluated scales, reaching
0.947 at the original resolution.
Its performance remains above 0.92 for resizing
factors between 0.8 and 1.4, while a more
substantial reduction is observed at 0.6.
This suggests that moderate resolution changes have
a relatively limited impact on its detection capability.

As illustrated in Fig.~\ref{fig:robustness}(c),
Gaussian noise causes more pronounced performance
degradation across most methods.
ConFD maintains the highest AUC at noise levels
from 0 to 9, but its advantage narrows as the
noise intensity increases, reaching approximately
0.84 at the highest noise level, comparable to DF-CBM.
Overall, ConFD demonstrates strong robustness
against common image perturbations, although
severe Gaussian noise remains challenging.

\end{document}